\documentclass[preprint,11pt,a4paper,authoryear]{elsarticle}
\usepackage[margin=2.5cm]{geometry}
\makeatletter
\g@addto@macro\@floatboxreset{\selectfont}
\makeatother
\usepackage[T1]{fontenc}
\usepackage{amsmath,amssymb,amsthm}
\usepackage{booktabs}
\usepackage{float}
\usepackage{tabularx}
\usepackage{microtype}
\usepackage{xcolor}
\usepackage{tikz}
\usepackage{graphicx}
\usepackage{adjustbox}
\usetikzlibrary{positioning,arrows.meta}
\usepackage[colorlinks=true,linkcolor=blue,citecolor=blue,urlcolor=blue]{hyperref}

\newcommand{\MPFN}{MCDA\_PFN}
\newcommand{\PI}{\textsc{Promethee~i}}
\newcommand{\PII}{\textsc{Promethee~ii}}
\newcommand{\Prom}{\textsc{Promethee}}
\newcommand{\EIII}{\textsc{Electre~iii}}
\newcommand{\Topsis}{\textsc{Topsis}}
\newcommand{\Vikor}{\textsc{Vikor}}
\newcommand{\Electre}{\textsc{Electre}}
\newcommand{\E}{\mathbb{E}}
\newcommand{\KL}{\mathrm{KL}}

\theoremstyle{definition}
\newtheorem{assumption}{Assumption}

\makeatletter
\def\ps@pprintTitle{\let\@oddhead\@empty\let\@evenhead\@empty\let\@oddfoot\@empty\let\@evenfoot\@empty}
\makeatother

\begin{document}

\begin{frontmatter}

\title{Preference elicitation without a fixed method: inferring a multi-criteria method and its parameters with a prior-data fitted network}

\author[ulb]{Gilles Dejaegere\corref{cor}}
\ead{gilles.dejaegere@ulb.be}
\cortext[cor]{Corresponding author.}
\address[ulb]{CoDE, \'Ecole polytechnique de Bruxelles, Universit\'e libre de Bruxelles (ULB), Avenue Franklin D.~Roosevelt 50, 1050 Brussels, Belgium}

\begin{abstract}
Elicitation procedures in multi-criteria decision aid infer the parameters of a method from the answers of a decision maker to a few questions.
The method is usually fixed before the elicitation starts, and the answers serve only to set its parameters.
We propose to infer the method together with its parameters.
A prior-data fitted network is a neural network trained once on simulated decision makers.
It receives the answered questions and returns, in a single evaluation, a posterior probability for each of six methods and a distribution over the parameters of each of them.
The simulated decision makers answer with noise, and may be indifferent or unable to compare.
The next question can be chosen as the most informative about the method or about its parameters.
With chosen questions, the most probable method is the true one for $56\%$ of simulated decision makers after $10$ answers and for $80\%$ after $25$.
These shares are those of the posterior computed by sequential Monte Carlo, which suggests that they are limited by the information in the answers and not by the network.
The set of the most probable methods that gathers $80\%$ of the probability holds $2.8$ methods after $10$ answers and $1.7$ after $25$, and contains the true method for about nine decision makers in ten.
The ranking of the elicited model agrees with that of the decision maker almost as well as when the true method is given, and better than when one method is assumed for all decision makers.
\end{abstract}


\end{frontmatter}

\section{Introduction}
\label{sec:introduction}

A multi-criteria method turns the values of alternatives on several criteria into preferences between these alternatives.
It does so through subjective parameters, such as weights, thresholds or value functions, which must reflect the preferences of a decision maker (DM).
Giving these parameters directly is demanding for the DM, more than judging a few alternatives as a whole~\citep{ru2022bayesian,grillo2025online}.
Elicitation procedures therefore infer them from questions that the DM can answer, most often a ranking or pairwise comparisons of a few alternatives~\citep{jacquet1982uta,eppe2014qeval,ru2022bayesian,grillo2025online}.

These procedures meet three difficulties.
Only a limited number of questions can be asked, and a few answers leave many parameter sets possible.
DMs are not fully consistent, so a DM can give answers that no parameter set reproduces, and a procedure that treats each answer as a constraint then has no solution~\citep{eppe2011biobjective}.
Finally, the method is usually fixed before the elicitation starts, whereas the DM may not reason as this method assumes.

We propose to address the three with a prior-data fitted network (PFN)~\citep{muller2022pfn}.
A PFN is a neural network trained on simulated data, which returns a Bayesian posterior distribution in a single evaluation.
Here the simulated data are DMs.
Each simulated DM follows one method of a set, with parameters drawn at random, and answers pairwise questions with noise.
Once trained, the network, which we call \MPFN, receives the answered questions of a new DM, and returns a probability for each method of the set together with a distribution over the parameters of each method.

A posterior distribution is defined for any number of answers, and its width shows what the answers have not yet determined.
Inconsistent answers are part of the simulation, so the network has seen them in training and treats them like any others.
The method that suits the DM is unknown, so it is inferred from the DM's answers.

While the network itself is a black box, it returns a method with its parameters, and not a ranking.
The method and its parameters can be read and discussed with the DM.
The method probabilities and the parameter distributions are also given.
This allows an analyst, who conducts the elicitation with the DM, to see how far the answers support the proposed method.
In line with the constructive view of decision aiding~\citep{roy1993decision}, the network does not claim that the DM reasons with a method: it proposes the method of the set that best accounts for the answers, as a working hypothesis for the discussion between the analyst and the DM.

The contributions of this work are:
\begin{enumerate}
\item a model of simulated DMs for six multi-criteria methods, with noisy answers, indifference and incomparability (Section~\ref{sec:dm});
\item a network, trained once on these DMs, that returns from a few pairwise answers a probability for each method and a distribution over the parameters of each (Sections~\ref{sec:model} to~\ref{sec:use});
\item the choice of the next question by its expected information on the method or on its parameters, computed from the outputs of the network with no additional training (Section~\ref{sec:selection});
\item an evaluation on simulated DMs, including DMs outside the model, against the posterior computed by sequential Monte Carlo and against elicitation with a fixed method (Section~\ref{sec:evaluation});
\item the trained network, public with a Python library\footnote{\url{https://gitlab.ulb.be/smg/mcda-pfn}} that returns the elicited model as an object of an existing library of multi-criteria methods~\citep{dejaegere2026ecosystem}.
\end{enumerate}

The approach can be used alone, with its own choice of the questions.
However, it does not need to replace existing elicitation procedures.
One evaluation takes less than $0.03$ seconds on a laptop (Section~\ref{sec:elicited}).
Therefore, the network can also run next to these existing procedures, on the answers that they collect, for instance to check the method that the analyst intends to use.

To the best of the author's knowledge, this work is the first to use a PFN for preference elicitation in multi-criteria decision aid (MCDA).
It covers six methods and simulated DMs, with one example on the published answers of a real person, and Section~\ref{sec:conclusion} gives its limits.

Section~\ref{sec:problem} states the problem and positions the approach against existing work.
Section~\ref{sec:dm} gives the set of methods and the model of the simulated DMs.
Section~\ref{sec:pfn} presents the network, its training and its use, including the choice of the questions.
Section~\ref{sec:evaluation} gives the evaluation procedure and the results, and Section~\ref{sec:conclusion} concludes.
Sections, tables and equations numbered with an S are in the online supplement.

\section{Problem description and related work}
\label{sec:problem}

\subsection{Problem description}
\label{sec:problemdescription}

A DM has preferences over a set $A$ of $n$ alternatives evaluated on $m$ criteria.
The value of alternative $a$ on criterion $j$ is $x_j(a)$, and these values form the performance table.
An elicitation can ask several types of questions, such as the choice of the best of several alternatives, a ranking of several alternatives or the comparison of two alternatives.
The answers to the first two can be written as pairwise comparisons.
The network therefore works on pairwise comparisons only, and the evaluation asks the questions as pairs.
We observe the answers of the DM to $T$ pairwise questions ``$a$ or $b$?'', with $T$ small.
Question $t$ is a pair $c_t = (a_t, b_t)$ of alternatives and $y_t$ is its answer.
The set of answered questions $D = \{ (c_t, y_t) \}_{t=1}^{T}$ is the knowledge base.

We consider a set of $K$ methods (Section~\ref{sec:methods}).
Our first aim is to assess how probable each method is given the answers of the DM, and which values of its parameters are plausible.
Our second aim is to produce one method with one value of its parameters such that the method, run on $A$, gives a pairwise preference relation compatible with the DM.
We write $M \in \{1, \dots, K\}$ for the method and $\beta$ for its parameters.

\subsection{Related work}
\label{sec:related}

Classical elicitation procedures work for one method, chosen beforehand.
For the additive value function, UTA infers the marginal value functions from a ranking of a few alternatives by linear programming~\citep{jacquet1982uta}.
Many value functions are compatible with the answers, and robust ordinal regression works with all of them~\citep{greco2008utagms}.
The same principle applies to \Electre{} and \Prom{}~\citep{greco2011electregkms,kadzinski2012extreme}, where one representative parameter set can then be selected~\citep{kadzinski2012representative}, and the compatible parameters can also be sampled~\citep{corrente2014smaa} or parameters inferred by an evolutionary algorithm~\citep{leyva2022electre3}.
Some procedures choose their questions, to divide the set of compatible weights evenly~\citep{eppe2014qeval}, to reduce the uncertainty on the best alternative~\citep{ciomek2017heuristics} or to maximise the expected information gain~\citep{vanvalkenhoef2016entropy}.
In all these procedures an answer is a constraint, so answers that contradict each other leave no compatible parameter set, and the conflicting constraints must be identified or their violation minimised~\citep{mousseau2003inconsistencies,eppe2011biobjective}.

Bayesian procedures replace the constraints by a likelihood, so noisy answers are allowed and the result is a distribution over the parameters.
For the additive value function, the posterior is obtained by a Metropolis-Hastings sampler~\citep{ru2022bayesian,grillo2025online} or by variational inference, in under one second, with questions chosen by Monte Carlo tree search~\citep{wang2025construction}.
\citet{jiang2025response} add the response time and the attention of the DM to the answers, with a posterior obtained by Hamiltonian Monte Carlo.
\citet{bourdache2019incremental} treat the weights of an ordered weighted average or of a Choquet integral in this way.
Each of these works fixes one model and runs inference again for each DM, and we found no Bayesian treatment of the parameters of \PII{} or \EIII{} from pairwise answers.

\citet{roy2013questions} give the analyst questions that guide the choice of a method, on the type of result expected, the scales of the criteria, the preference information that the DM can give, and the compensation and interaction between criteria.
The tools that help to choose a method recommend it from features of the decision problem, by rules, and do not use the answers of the DM~\citep{watrobski2019framework,cinelli2022mcdamss}.
Preference data have been used to choose the form of a value-based model, such as the pairs of interacting criteria of a Choquet integral~\citep{arcidiacono2020sorting,gilbert2023hybrid}, and \citet{kadzinski2025sorting} indicate from experiments when each variant of UTADIS should be used.
\citet{martyn2023deep} turn eight MCDA models into neural networks, among them \Topsis, UTADIS, and versions of \Prom{} and \Electre, with one network trained for each dataset and each model, as \citet{bresson2020} do for hierarchical Choquet integrals.
The choice among the models is not automatic: the authors note that the networks could be aggregated in a single one that would activate the approach that fits best, and recall that \citet{hanne1997} suggested neural networks to choose a method from a predefined pool.
Outside MCDA, the question of which model a person follows has been studied for theories of choice under risk, with questions chosen for their mutual information with the model~\citep{cavagnaro2010ado,cavagnaro2013risky}, and for decision strategies in psychology~\citep{lee2016strategy}.
There the inference is computed again for each person, and the models are not multi-criteria methods.

Amortised inference trains a network once on simulated data, after which inference for new data is a single evaluation of the network.
A prior-data fitted network approximates in this way the Bayesian posterior predictive distribution~\citep{muller2022pfn}.
Other networks return posterior probabilities of competing models~\citep{radev2021comparison,elsemuller2023hierarchical}, distributions over discrete and continuous latent variables together~\citep{chang2025ace}, or the posterior and the next query~\citep{huang2025aline}.
None of these works concerns preferences.
PABBO does: it is a transformer trained once on simulated tasks that conditions on pairwise comparisons and chooses the next pair~\citep{zhang2025pabbo}, but its aim is to find the optimum of a function, and it outputs nothing that can be interpreted.

Learning MCDA parameters with a neural network is therefore not new, and neither are Bayesian inference of preferences from a few pairwise comparisons and the choice of a question by its expected information gain, which is our criterion (Section~\ref{sec:selection}).
We found no work that applies amortised inference to MCDA models, and none that infers a multi-criteria method, be it an aggregation or an outranking method, from the answers of the DM.
Our contribution is one network, trained once on simulated DMs who follow named methods, that returns probabilities over a set of methods and a distribution over the parameters of each, including for outranking methods.

\section{Model of a decision maker}
\label{sec:dm}

This section gives the model of a simulated DM: the methods that a DM can follow, the way a DM answers, and the priors.
Every assumption about the DM is in this model.
It is used to draw the training tasks (Section~\ref{sec:pfntraining}) and the test tasks (Section~\ref{sec:testsets}).

\subsection{Set of methods}
\label{sec:methods}

The set is built around methods that have a large literature of their own.
AHP~\citep{vaidya2006ahp}, \Prom~\citep{behzadian2010promethee} and \Electre~\citep{govindan2016electre} each have a review of their applications, and the review of \Electre{} covers $686$ papers.
\Topsis{} and \Vikor{} are compared by \citet{opricovic2004vikor}.
Table~\ref{tab:methods} lists the six methods of the set.

\begin{table}[H]
\centering
\caption{Methods of the set and their parameters.}
\label{tab:methods}
\begin{tabularx}{\textwidth}{>{\raggedright\arraybackslash}p{7.6cm}>{\raggedright\arraybackslash}X}
\toprule
Method & Parameters \\
\midrule
Additive value function (UTA form) & weights, one piecewise-linear marginal value function per criterion \\
\Topsis~\citep{opricovic2004vikor} & weights \\
\Vikor~\citep{opricovic2004vikor} & weights, compromise parameter $v$ \\
\Prom~\citep{brans2016promethee} & weights $w_j$, indifference threshold $q_j$ and preference threshold $p_j$ per criterion \\
\EIII~\citep{roy1978electre3,figueira2005electre} & weights, indifference, preference and veto thresholds per criterion \\
2-additive Choquet integral~\citep{grabisch1997kadditive} & one Shapley value per criterion, one interaction index per pair of criteria \\
\bottomrule
\end{tabularx}
\end{table}

Where methods form a family, as for \Prom{} and \Electre, the set contains one representative of the family.
In the \Prom{} family, a DM who compares two alternatives uses the preference indices of these two alternatives only, while \PI, \PII{} and other variants differ in how they build a ranking from all the alternatives.
The answers therefore cannot tell these methods apart.
The network elicits the parameters that enter a pairwise comparison, which are the weights $w_j$ and the thresholds $q_j$ and $p_j$ of the preference functions.
They are enough to run \PI{} and \PII, and \PII{} is the default.
A method that needs other parameters, such as \Prom{}~$\gamma$~\citep{dejaegere2023gamma} with its own thresholds, requires an additional step after the elicitation, which is not treated here.
The same holds for the \Electre{} family: the network elicits the parameters of the credibility degrees of \EIII, which can be exploited by the distillations or by another procedure.
The choice of the method inside a family does not enter the training of the network.
The weighted sum is not a separate method of the set.
It is the additive value function with linear marginal value functions and the Choquet integral with no interaction, so a DM who uses a weighted sum is represented by both.
AHP is covered in the same way, since with a given performance table it aggregates by a weighted sum.
What is specific to AHP is the way the DM states weights and scores, which is another elicitation protocol than ours.
The ratios of weights that AHP asks of the DM can be computed afterwards from the elicited weights, as $w_j / w_l$, so that the DM can compare them with ratios stated directly.
The network returns the distribution of each weight separately, so these ratios come without their uncertainty.

Without loss of generality, all criteria are to be maximised.
Each criterion is scaled to $[0,1]$ on the alternatives of the performance table:
\begin{equation}
\label{eq:scaling}
x_j(a) \leftarrow \frac{x_j(a) - \min\limits_{a' \in A} x_j(a')}{\max\limits_{a' \in A} x_j(a') - \min\limits_{a' \in A} x_j(a')} .
\end{equation}
Thresholds are expressed as fractions of the range of the criterion.
From here on $x_j(a)$ denotes the scaled value.
For the additive value function, \Prom, \EIII{} and \Vikor, the scaling does not restrict the rankings that the method can produce: weights and thresholds are expressed on the new scale, and \Vikor{} already normalises the criteria in this way~\citep{opricovic2004vikor}.
\Topsis{} is usually defined with a vector normalisation, which can give another ranking.
The \Topsis{} of the set uses Equation~\eqref{eq:scaling} as its normalisation, a variant reported by \citet[Section~4.2]{opricovic2004vikor}, so its ideal and anti-ideal points are $1$ and $0$ on every criterion.
The Choquet integral compares the values of different criteria with each other, and is computed on the scaled values.
In every method the weights $w_j$ are non-negative and sum to one, as are the Shapley values of the Choquet integral.

Between two alternatives, a method with its parameters gives one of four relations: $a$ is preferred to $b$, $b$ is preferred to $a$, the two are indifferent, or they are incomparable.
The additive value function, \Topsis, \Vikor{} and the Choquet integral give a score $s(a)$ to each alternative and rank the alternatives by this score, so they never give incomparability.
We call these four the aggregation methods.
\Prom{} and \EIII{} first compare the alternatives two by two on each criterion, and \PI{} and \EIII{} can leave two alternatives incomparable.
Section~\ref{sec:promdm} details how a DM who uses \Prom{} is simulated, and Section~\ref{sec:ranges} summarises the other methods.

\subsection{Answers and assumptions}
\label{sec:answers}

\begin{assumption}
\label{as:set}
A simulated DM has a preference structure that is represented by one method of the set with given parameters $\beta$, which do not change during the elicitation.
\end{assumption}

DMs are known not to be fully consistent, so a simulated DM always answers with noise.
At each question, the DM perceives the quantities that the method compares with Gaussian errors of mean $0$ and standard deviation $\sigma$.
The possible answers are ``$a$'', ``$b$'', ``indifferent'' and ``I cannot compare'', for the DMs of every method, and thresholds separate them.
Each DM has their own noise level $\sigma$ and their own thresholds, drawn once.
Together they are the answering parameters $\eta$ of the DM.
They describe how the DM answers and are not parameters of the method: the network does not estimate them, and the elicited model is run on its own scores, with no noise and no answering threshold.
Section~\ref{sec:promdm} shows the noise and the thresholds for a \Prom{} DM, and Section~\ref{sec:ranges} for the other methods.

Besides Assumption~\ref{as:set}, the model contains three assumptions.
\begin{assumption}
\label{as:independence}
Given $(M, \beta, \eta)$, the answers to different questions are independent: the errors of the DM are drawn anew for each question, and an answer does not depend on the questions asked before.
\end{assumption}
\begin{assumption}
\label{as:questions}
The questions are chosen without knowledge of $(M, \beta, \eta)$.
\end{assumption}
\begin{assumption}
\label{as:prior}
Before any answer, all methods are equally probable, and the parameters of a method follow the prior of that method.
\end{assumption}

\subsection{A \Prom{} decision maker}
\label{sec:promdm}

We detail the simulated DM for \Prom.
The DMs of the other methods follow the same principle (Section~\ref{sec:ranges}).

\paragraph{Method}
With $d_j = x_j(a) - x_j(b)$, the preference of $a$ over $b$ on criterion $j$ is the linear preference function with indifference threshold $q_j$ and preference threshold $p_j \ge q_j$:
\begin{equation}
\label{eq:prefunction}
P_j(a,b) = \begin{cases}
\min\Big( 1, \max\Big( 0, \dfrac{d_j - q_j}{p_j - q_j} \Big) \Big) & \text{if } p_j > q_j , \\
1 & \text{if } p_j = q_j \text{ and } d_j > q_j , \\
0 & \text{if } p_j = q_j \text{ and } d_j \le q_j .
\end{cases}
\end{equation}
Four of the six usual types of preference function~\citep{brans2016promethee} have this form.
They are the usual function ($q_j = p_j = 0$), the U-shape ($q_j = p_j > 0$), the V-shape ($q_j = 0 < p_j$) and the linear function with indifference ($0 < q_j < p_j$).
The level and Gaussian functions are not covered.
The preference index is $\pi(a,b) = \sum_j w_j P_j(a,b)$.
\Prom{} ranks the alternatives by flows computed over all of them~\citep{brans2016promethee}.
These flows depend on all the alternatives of $A$, whereas the preference indices $\pi(a,b)$ and $\pi(b,a)$ are defined by the two alternatives alone, so we assume that the DM answers a question from them.

\paragraph{Answers}
The noise is on the two preference indices of the pair.
The DM perceives
\begin{equation}
\label{eq:noisypi}
\tilde\pi(a,b) = \pi(a,b) + \varepsilon_{ab}, \qquad \tilde\pi(b,a) = \pi(b,a) + \varepsilon_{ba}, \qquad \varepsilon_{ab}, \varepsilon_{ba} \sim \mathcal{N}(0, \sigma^2) .
\end{equation}
The DM has an incomparability threshold $T_J$ and an indifference threshold $T_I$.
The DM answers
\begin{itemize}
\item ``I cannot compare'' if both perceived indices are at least $T_J$,
\item otherwise, ``indifferent'' if the two perceived indices differ by at most $T_I$,
\item otherwise, the alternative with the larger perceived index.
\end{itemize}
The probability of each answer, which the posterior of Section~\ref{sec:q5} needs, is given in Section~S1.

\paragraph{Priors}
The weights follow a flat Dirichlet distribution, which gives the same density to all non-negative weight vectors that sum to one.
This prior of the weights is the same in every method of the set.
For each criterion, the type of preference function is drawn among the four types above, each with probability $1/4$, independently of the other criteria.
For the linear function with indifference, $q_j$ is uniform on $[0, 0.3]$ and $p_j$ is uniform on $[q_j, 1]$, both as fractions of the range of the criterion.
For the U-shape, $q_j = p_j$ is uniform on $[0, 0.3]$, and for the V-shape, $p_j$ is uniform on $[0, 1]$.
The type is not an output of the network, which returns $q_j$ and $p_j$ only.
The weights of a DM are independent of the other parameters.
The answering parameters are $\eta = (\sigma, T_I, T_J)$.
$T_I$ is uniform on $[0, 0.15]$ and $T_J$ is uniform on $[0.25, 0.55]$.
The noise level $\sigma$ follows the rule common to all methods (Section~\ref{sec:ranges}).

\subsection{Decision makers of the other methods}
\label{sec:ranges}

The four aggregation methods give a score $s(a)$ to each alternative and have no preference index.
Their DMs answer by the same three-step rule as a \Prom{} DM, in which two quantities $u(a,b)$ and $u(b,a)$, defined below, replace $\pi(a,b)$ and $\pi(b,a)$.
Let $W(a,b) = \sum_j w_j\, |x_j(a) - x_j(b)|$ be the total weighted difference between the two alternatives, computed with the weights of the method (the Shapley values for the Choquet integral, and the marginal values in place of the $x_j$ for the additive value function).
What speaks for $a$ and what speaks for $b$ are
\begin{equation}
\label{eq:strengths}
u(a,b) = \tfrac{1}{2} \big( W(a,b) + s(a) - s(b) \big), \qquad u(b,a) = \tfrac{1}{2} \big( W(a,b) - s(a) + s(b) \big) .
\end{equation}
Their difference is the difference of the two scores, and their sum is $W(a,b)$.
For the additive value function they are the weighted advantages of $a$ over $b$ and of $b$ over $a$, summed over the criteria.
The DM perceives each of them with a Gaussian error of standard deviation $\sigma / \sqrt{2}$, so that the error on their difference is $\sigma$.
The DM answers ``I cannot compare'' if both perceived quantities are at least a threshold $T_J$, otherwise ``indifferent'' if they differ by at most $\delta$, and otherwise the alternative with the larger one.
So $\eta = (\sigma, \delta, T_J)$.
Such a DM cannot compare two alternatives that each have large advantages over the other, even when these advantages compensate in the score.
The literature gives several causes of incomparability, among them a lack of information and strong conflicting information~\citep{roy1985methodologie,vincke1992multicriteria,tsoukias1997extended,ozturk2005preference}.
This work does not treat a lack of information, so two alternatives are considered incomparable when each has significant advantages over the other.
Without this answer for the aggregation methods, a single ``I cannot compare'' would tell the network that the method is \Prom{} or \EIII.
A DM of \EIII{} perceives the two credibility degrees of the pair with errors, as a \Prom{} DM does for the preference indices, and answers with a cut level $\lambda$ and a discrimination threshold $T_I$, so $\eta = (\sigma, \lambda, T_I)$.
The DM answers ``I cannot compare'' if both perceived degrees are below $\lambda$, otherwise ``indifferent'' if they differ by at most $T_I$, and otherwise the alternative with the larger degree.

If the DMs of one method answered ``indifferent'' or ``I cannot compare'' more often than those of another, or made more errors, the network could recognise the method from the frequency of the answers alone.
This would happen with the same ranges of the thresholds and of the noise for every method, because they are expressed in units of the quantity compared, and the scores of two methods do not have the same spread.
The ranges are therefore chosen so that the DMs of every method give about the same share of each answer: ``indifferent'' to $9$ to $11\%$ of the questions, ``I cannot compare'' to $9$ to $11\%$, and $7$ to $10\%$ of the answers changed by the noise.
These shares are averages over the DMs of a method.
The thresholds are drawn for each DM, so some DMs never answer ``indifferent'', some never answer ``I cannot compare'', and a few give neither answer.
The network is therefore also trained on such DMs, and a DM is not required to use the four answers.
The spread of a method is the standard deviation, over simulated DMs and questions, of the quantity that its DMs compare: the difference of the two scores, the preference index or the credibility degree.
The noise level $\sigma$ of a DM is this spread multiplied by a factor whose logarithm is uniform, between $0.02$ and $0.4$.
Section~S1 gives, for each method, the quantity compared, the answer rule, the priors and the ranges of the answering thresholds.

\section{A prior-data fitted network for elicitation}
\label{sec:pfn}

\subsection{Posterior of the method and of the parameters}
\label{sec:posterior}

Let $\psi = (M, \beta, \eta)$ gather the unknown quantities of a DM.
The observations are the knowledge base $D$, in which each question is given by the scaled values of its two alternatives.
The prior $p(\psi)$ and the observation model $p(D \mid \psi)$ of Section~\ref{sec:dm} define the posterior distribution
\begin{equation}
\label{eq:bayes}
p(\psi \mid D) = \frac{p(\psi)\, p(D \mid \psi)}{p(D)}, \qquad p(D) = \int p(\psi)\, p(D \mid \psi)\, d\psi .
\end{equation}
Under Assumptions~\ref{as:independence} and~\ref{as:questions}, the likelihood of the knowledge base is a product over the answers:
\begin{equation}
\label{eq:lik}
p(D \mid M, \beta, \eta) \propto \prod_{t=1}^{T} p(y_t \mid c_t, M, \beta, \eta) ,
\end{equation}
where the omitted factor is the probability of the questions and does not depend on $(M, \beta, \eta)$.
The marginal likelihood of method $k$ averages Equation~\eqref{eq:lik} over the parameters and the answering parameters:
\begin{equation}
\label{eq:marginal}
p(D \mid M = k) \propto \int\!\!\int p(\beta \mid k)\, p(\eta \mid k) \prod_{t=1}^{T} p(y_t \mid c_t, k, \beta, \eta) \, d\beta\, d\eta .
\end{equation}
The posterior of the method and that of the parameters of method $k$ follow from Equation~\eqref{eq:bayes}:
\begin{align}
\label{eq:postmethod}
p(M = k \mid D) &= \frac{p(D \mid M = k)}{\sum\limits_{l=1}^{K} p(D \mid M = l)} , \\
\label{eq:postparam}
p(\beta \mid D, M = k) &\propto p(\beta \mid k) \int p(\eta \mid k) \prod_{t=1}^{T} p(y_t \mid c_t, k, \beta, \eta) \, d\eta .
\end{align}

Two properties of this posterior follow from Equations~\eqref{eq:marginal} and~\eqref{eq:postmethod}.
First, the marginal likelihood of a method averages over the prior of its parameters $\beta$, and does not take their best value.
The posterior therefore does not favour a method for having more parameters.
When two methods explain the answers equally well for some values of their parameters, the more probable one is the method whose prior gives more mass to such values.
Second, two methods can give the same answers for some values of their parameters: an additive value function with linear marginal value functions and a Choquet integral with no interaction are the same weighted sum.
For such a DM, the correct posterior shares the probability between the two methods.

\subsection{Principle of a prior-data fitted network}
\label{sec:bayes}

\begin{figure}[H]
\centering
\resizebox{0.92\textwidth}{!}{%
\begin{tikzpicture}[
  box/.style={draw, rounded corners, align=center, minimum height=9mm, inner sep=4pt, font=\small},
  data/.style={align=center, font=\small},
  arr/.style={-{Latex}, thick},
  node distance=5mm and 8mm]
\node[box] (prior) {Prior\\ $p(\psi)$};
\node[data, right=of prior] (psi) {$\psi = (M, \beta, \eta)$};
\node[box, right=of psi] (obs) {Simulated DM\\ answers $T$ questions};
\node[data, right=of obs] (D) {$D$};
\node[box, right=of D] (net) {Network\\ $q_\theta$};
\node[data, right=of net] (q) {$q_\theta(\cdot \mid D)$};
\node[box, below=of q] (loss) {Loss\\ $- \log q_\theta(z \mid D)$};
\draw[arr] (prior) -- (psi);
\draw[arr] (psi) -- (obs);
\draw[arr] (obs) -- (D);
\draw[arr] (D) -- (net);
\draw[arr] (net) -- (q);
\draw[arr] (q) -- (loss);
\draw[arr] (psi) |- node[pos=0.75, below, font=\small] {$z = g(\psi)$} (loss);
\draw[arr, dashed] (loss.north west) -- (net.south east);
\end{tikzpicture}%
}

\vspace{2mm}

\begin{tikzpicture}[
  box/.style={draw, rounded corners, align=center, minimum height=9mm, inner sep=4pt, font=\small},
  data/.style={align=center, font=\small},
  arr/.style={-{Latex}, thick},
  node distance=11mm and 8mm]
\node[data] (D) {$D$\\ of a real DM};
\node[box, right=of D] (net) {Network $q_\theta$\\ $\theta$ fixed};
\node[data, right=of net] (q) {$q_\theta(\cdot \mid D) \approx p(z \mid D)$\\ for $z = M$ and for each parameter};
\draw[arr] (D) -- (net);
\draw[arr] (net) -- (q);
\end{tikzpicture}
\caption{Top: one training task. The network receives $D$ only. The simulated $\psi$ is used twice, to produce the answers and to compute the loss. The dashed arrow is the gradient step that changes $\theta$. Bottom: use after training.}
\label{fig:pfnschema}
\end{figure}
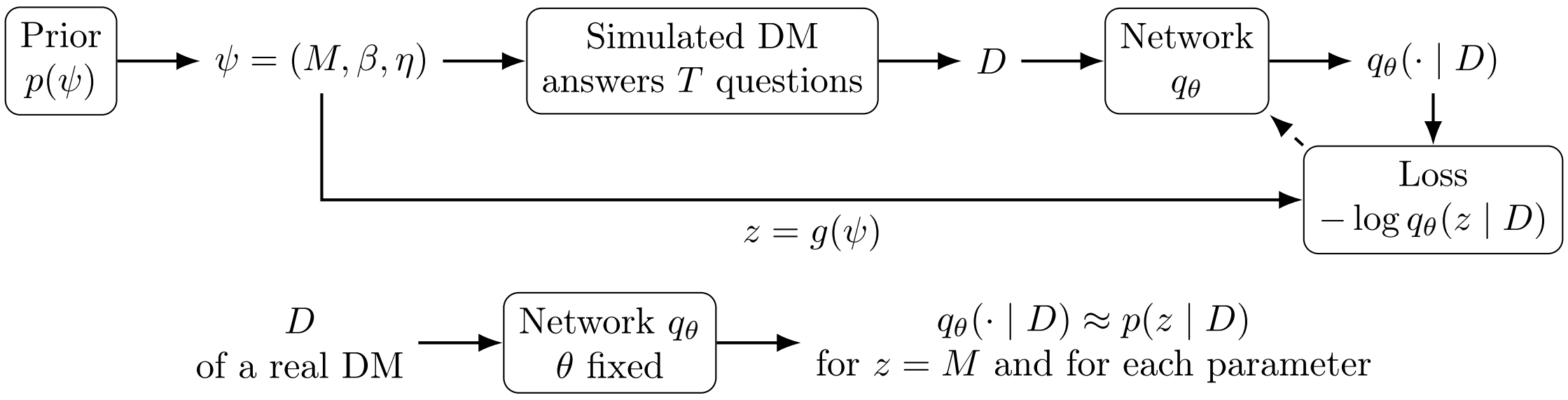

We are interested in functions $z = g(\psi)$ of the unknown quantities: the method $M$, or one parameter of a method, for instance the weight of a criterion.
The integral in Equation~\eqref{eq:bayes} rarely has a closed form.
Sampling methods such as Markov chain Monte Carlo need the value of $p(D \mid \psi)$ at many points $\psi$, and are run again for each new $D$, that is for each DM and after each new answer of that DM.
A PFN replaces this computation by a function $q_\theta(z \mid D)$, a neural network with coefficients $\theta$, that maps the observations $D$ to a probability distribution over $z$~\citep{muller2022pfn}.
It is trained once, on simulated DMs for which $\psi$ is known (Section~\ref{sec:pfntraining}), and then applied to the knowledge base of a real DM (Figure~\ref{fig:pfnschema}).
The probabilities of the methods that the network returns approximate Equation~\eqref{eq:postmethod}, and each histogram approximates the marginal of Equation~\eqref{eq:postparam} for one component of $\beta$.
The network never computes the integrals of these equations: it is trained on draws of the model.

\subsection{The network}
\label{sec:model}
\label{sec:input}
\label{sec:output}

The knowledge base is a set: its size varies, and under Assumption~\ref{as:independence} its order carries no information.
PFNs use a transformer, which accepts any number of elements and can be made insensitive to their order~\citep{vaswani2017attention,muller2022pfn}.
It represents each element by a vector and updates all the vectors in successive layers, in which each vector receives a weighted average of the others, an operation called attention.

\MPFN{} has three modules.
\begin{enumerate}
\item The \emph{embedding} turns each answered question into vectors, one per criterion.
\item The \emph{transformer} combines these vectors and returns one summary vector per criterion.
\item The \emph{heads} read the summary vectors. The method head returns a probability for each of the $K$ methods, and the parameter heads return, for each method, a histogram for each of its parameters.
\end{enumerate}
The modules are trained together, and all the outputs come from one evaluation of the network.
The same network handles every number of criteria $m$ and of answers $T$.

A parameter is not returned as a single value.
Its interval is cut into $64$ bins of equal width, and the network returns a probability for each bin, with a density that is constant inside a bin.
\citet{muller2022pfn} call such a histogram a Riemann distribution and choose bins of equal prior probability, where we use bins of equal width.
The weights, the thresholds and the Shapley values of the Choquet integral have one histogram per criterion.
The interaction indices of the Choquet integral have one histogram per pair of criteria, in which the index is expressed as a fraction of the largest absolute value that monotonicity allows.
Section~S4 gives a diagram of the network, the equations of the three modules and the support of each histogram.

\subsection{Training}
\label{sec:pfntraining}

A \emph{task} is one draw $\psi \sim p(\psi)$ followed by one draw $D \sim p(D \mid \psi)$: a simulated DM, with a method, its parameters and a way of answering, together with a performance table and the answers of that DM to $T$ questions.
The network receives $D$ only.
The value $z = g(\psi)$ is used afterwards, to measure how much probability the network gave to it.

\paragraph{Training tasks}
\label{sec:tasks}
\label{sec:generative}
The training tasks are drawn in the following order.
\begin{enumerate}
\item The number of alternatives $n$ is uniform on $\{5, \dots, 50\}$ and the number of criteria $m$ is uniform on $\{2, \dots, 10\}$.
\item The performance table is drawn with independent criteria, with correlated criteria or without dominated alternatives, each with probability $1/3$, then scaled by Equation~\eqref{eq:scaling}.
\item The true method $M$ is uniform on the set of methods, $p(M = k) = 1/K$.
\item The true parameters $\beta$ are drawn from the prior $p(\beta \mid M)$ of the method (Section~\ref{sec:dm}).
\item The answering parameters $\eta$ are drawn from $p(\eta \mid M)$ (Section~\ref{sec:ranges}).
\item The number of answers $T$ is uniform on $\{0, \dots, \min(60, n(n-1)/2)\}$, and the questions $c_1, \dots, c_T$ are pairs drawn without replacement among the pairs of $A$, in random order and orientation.
\item Each answer $y_t$ is drawn from $p(y \mid c_t, M, \beta, \eta)$, independently of the other answers (Section~\ref{sec:dm}).
\item With probability $0.1$, all the answers $y_1, \dots, y_T$ are permuted at random between the questions, and $M$ and $\beta$ are kept as targets.
\end{enumerate}
In step 6 a question is never asked twice to the same DM.
A real DM who receives the same question again remembers the first answer, so the two answers would not be independent as Assumption~\ref{as:independence} requires.

Step 8 is there for the DMs that no method of the set explains.
The method probabilities sum to one, so the network could otherwise give a high probability to one method for such a DM.
Once permuted, the answers no longer depend on the questions and carry little information about the method.
On these tasks the loss is lowest when the network returns probabilities close to the prior, that is nearly equal for the six methods.
The network thus learns to return flat probabilities when the answers have no structure.
Its outputs approximate the posterior of an extended model, in which one knowledge base in ten has permuted answers.
The validation and test tasks contain no permuted answers, and permuted answers are tested separately (Section~\ref{sec:outside}).

\paragraph{Loss}
For one quantity $z = g(\psi)$, the loss of a task is $- \log q_\theta( g(\psi) \mid D )$.
It is small when the network gave a high probability to the value of $z$ that was actually drawn.
The coefficients $\theta$ are chosen to minimise its expectation:
\begin{equation}
\label{eq:loss}
L(\theta) = \E_{\psi \sim p(\psi),\; D \sim p(D \mid \psi)} \big[ - \log q_\theta\big( g(\psi) \mid D \big) \big] .
\end{equation}
Computing $L$ requires draws from the prior and from the observation model only, and never the value of $p(D \mid \psi)$ nor the posterior.

\MPFN{} has several outputs, and its loss for a task is the sum of the loss of the method head, with $z = M$, and of the mean of the losses of the parameter heads of the true method.
The heads of the other methods receive no loss from that task.

The expectation is estimated by simulation, with new tasks drawn at every training step.
No task is used twice, so the network cannot memorise a finite training set.
The loss is followed on a fixed set of validation tasks, and the coefficients with the lowest validation loss are kept.

\paragraph{Minimiser of the loss}
The loss of Equation~\eqref{eq:loss} is minimal when $q_\theta(\cdot \mid D)$ is the posterior $p(z \mid D)$ for every $D$.
\citet[Insight~1 and Corollaries~1.1 and~1.2]{muller2022pfn} prove this when $z$ is the next observation, and their argument applies to any function of $\psi$: the loss equals the Kullback-Leibler divergence between the posterior and the output of the network, averaged over $D$, plus a term that does not depend on $\theta$.
Networks that return the posterior of a model index or of a parameter are trained with the same loss~\citep{chang2025ace,radev2021comparison}.
At the minimum, the method head therefore returns the posterior of Equation~\eqref{eq:postmethod}.
A parameter head of method $k$ receives a loss from the tasks whose true method is $k$ only, so each bin of its histogram returns the probability that the parameter falls in that bin under Equation~\eqref{eq:postparam}.

A trained network only approaches this minimiser, to the extent that it is large enough and trained long enough, and on average over the knowledge bases that the simulator produces.
The value of the loss does not say how close it is, since the minimum of $L$ is not zero.
We therefore compare the output of the network with the posterior computed by sequential Monte Carlo on test tasks (Section~\ref{sec:q5}).

\paragraph{Training cost}
The prior and the observation model are fixed by training, and changing them, for instance adding a method to the set, requires a new training.

The network evaluated in Section~\ref{sec:evaluation} has $7.8$ million coefficients.
It was trained for $14$ hours on one NVIDIA RTX A6000 GPU, on $59.6$ million tasks, with one random seed.
The coefficients kept were reached after $56.6$ million tasks.
Section~S2 gives the table generators, the loss of a task, the training step and the settings.

\subsection{Outputs and elicited model}
\label{sec:use}
\label{sec:elicited}

The method probabilities sum to one over the set of methods, so they cannot say that none of these methods fits the DM.
Each histogram is conditional on its method, so any method of the set can be instantiated from its own parameter heads, whatever its probability, although these heads are less well trained on knowledge bases that their method explains badly.
Each histogram is a marginal: dependencies between parameters, for instance between the weights of two criteria or between $q_j$ and $p_j$, are not represented.

The elicited model is the most probable method, run with the means of its parameter histograms.
These means need not satisfy the constraints of the method exactly (weights that sum to one, $q_j \le p_j$, non-decreasing marginal value functions), so they are adjusted to satisfy them before the method is run.
For \Vikor, the elicited parameter $v$ is converted to the parameter of the standard method for the table at hand.
Every result of Section~\ref{sec:evaluation} is obtained by running this elicited model on the set of alternatives.
The public library returns it as a method object of the library of \citet{dejaegere2026ecosystem}, which the analyst runs and inspects like any other.
With $25$ answers, one evaluation of the network takes between $0.02$ and $0.03$ seconds on a laptop processor, for $20$ alternatives on $5$ criteria and for $50$ alternatives on $10$ criteria.

The analyst can compare the elicited model with the model obtained under another method, for instance one that the DM finds easier to discuss.
With few answers the method head often hesitates between two or three methods.
We call \emph{set of plausible methods} the methods taken in decreasing order of probability until their probabilities sum to at least $0.8$.
It is the list of methods that the analyst should still consider, and the elicited model is its first element.
The width of a histogram indicates how well the answers given so far determine the parameter.

\subsection{Choice of the next question}
\label{sec:selection}

The next question depends on two settings, and the Python library offers all their combinations.
\begin{itemize}
\item \emph{Candidates.} The candidate questions are the pairs of $A$ that have not been asked, or pairs of constructed alternatives, which are not in $A$ and whose value on each criterion is drawn uniformly in $[0,1]$.
\item \emph{Rule.} With random questions, the next one is drawn uniformly among the candidates, which is how the questions of the training tasks are drawn.
With chosen questions, it is the candidate whose answer is expected to be the most informative about a target: the method, its parameters, or both.
\end{itemize}
Unless stated otherwise, the tests of Section~\ref{sec:evaluation} use chosen questions among the pairs of $A$, with the method as target.
Section~\ref{sec:qquestions} compares this setting with random questions, with constructed alternatives and with the target ``both''.

The expected information of an answer is the criterion known as BALD~\citep{houlsby2011bald}.
A question is informative when its answer is uncertain overall, while each plausible DM, taken separately, would answer it with confidence.
Choosing a question from the answers given so far is also what Q-Eval does for \PII~\citep{eppe2014qeval}.
For every target, the information is computed from the outputs of \MPFN, by drawing parameter sets from the histograms of each method and comparing the answers that they predict.
This needs no additional training and leaves \MPFN{} unchanged.
The computation treats the outputs of the network as the posterior, draws each parameter from its own histogram independently of the others, and draws the answering parameters from their prior.

Assumption~\ref{as:questions} holds for random questions.
When the next question is chosen from the previous answers, the factor omitted in Equation~\eqref{eq:lik} still does not depend on $(M, \beta, \eta)$, so the posteriors of Equations~\eqref{eq:postmethod} and~\eqref{eq:postparam} are unchanged.
The distribution $p(D)$ of the knowledge bases is however no longer that of training.
The network is accurate on average over the knowledge bases of training only (Section~\ref{sec:pfntraining}), so its accuracy on chosen questions has to be measured.

\section{Evaluation}
\label{sec:evaluation}

The network is evaluated on simulated DMs, whose method and parameters are known.
The tests answer three main questions.
\begin{enumerate}
\item Can our approach find the method of the DM?
\item Can our approach produce a method consistent with the preferences of the DM?
\item Can our approach find the parameters of the DM?
\end{enumerate}
Three additional questions concern the validity of the approach, its limits and the choice of the questions.
\begin{enumerate}
\item[A.] Are the outputs of the network the Bayesian posterior?
\item[B.] What does our approach return for a DM who does not follow the model of the simulated DMs?
\item[C.] What does the choice of the questions bring?
\end{enumerate}
Section~\ref{sec:procedure} gives the procedure common to all tests, Sections~\ref{sec:qmethod} to~\ref{sec:q3} answer the main questions, and Sections~\ref{sec:q5} to~\ref{sec:qquestions} the additional ones.
Section~\ref{sec:example} then applies the network to the published answers of a real person.

\subsection{Baselines and test sets}
\label{sec:procedure}

The target is $10$ to $25$ answers, and no test uses more than $40$.
Unless stated otherwise, the questions are chosen among the pairs of $A$ with the method as target (Section~\ref{sec:selection}).

\paragraph{Baselines}
\label{sec:baselines}
\MPFN{} is compared with four types of baselines (Table~\ref{tab:baselines}).
The baselines of types (b) and (c) know the true method of the DM, which is not available in practice.
Baseline (c) uses no other answer of the DM: it draws simulated DMs of that method from the prior and weights them by the probability that they give to the answers.
For the additive value function, baseline (b) is a linear programme of the UTA type on the pairwise answers~\citep{jacquet1982uta}.
For the Choquet integral it is a linear programme on the Shapley values and the interaction indices, of the type of \citet{marichal2000weights}.
For \PII{} it is the analytic centre of the polytope of the weights compatible with the answers, a weight vector in the middle of this polytope~\citep{eppe2014qeval}, with the thresholds fixed, once to those of the DM and once to default values.
All three ignore the answers ``I cannot compare'', and the last also ignores ``indifferent'' (details in Section~S5).
We implemented no classical baseline for the three other methods.
More recent procedures that treat noisy answers are Bayesian~\citep{ru2022bayesian}, and they are represented by baseline (c).

\begin{table}[H]
\centering
\caption{Types of baselines.}
\label{tab:baselines}
\small
\begin{tabularx}{\textwidth}{@{}l>{\raggedright\arraybackslash}p{3.3cm}>{\raggedright\arraybackslash}X>{\raggedright\arraybackslash}p{4.4cm}@{}}
\toprule
 & Type & What it does & Role \\
\midrule
(a) & No elicitation & weighted sum with equal weights, no question asked & floor \\
(b) & Classical elicitation with the method known & true method of the DM, with a disaggregation procedure from the literature of that method & classical procedure of that method \\
(c) & Bayesian elicitation with the method known & true method of the DM, posterior of its parameters under the model of Section~\ref{sec:dm}, computed by sequential Monte Carlo & best that can be done when the method is known, and reference for the outputs of the network \\
(d) & Bayesian elicitation with a wrong method & as (c), but with one method assumed for every DM, first \PII, then the additive value function & effect of assuming a wrong method \\
\bottomrule
\end{tabularx}
\end{table}

\paragraph{Test sets}
\label{sec:testsets}
A fixed test set of $1000$ tasks per method is drawn once as in Section~\ref{sec:tasks}, except that $n$ is at least $10$ so that $40$ questions can be asked, with random seeds that are not used in training or validation, so the test DMs are new DMs of the same generative model.
Every test uses these tasks, unless stated otherwise.
The test tasks are stored, and every approach receives the same ones.
The answer of a DM to each pair of $A$ is drawn once in advance, so that two approaches that ask the same question receive the same answer.
The questions are chosen from the outputs of \MPFN, and the baselines of types (c) and (d) receive the same answered questions.
Comparisons are therefore paired.
The intervals given with the measures are $95\%$ bootstrap intervals: the test tasks are redrawn with replacement $1000$ times, the measure is computed on each redraw, and the interval runs from the $2.5$th to the $97.5$th percentile of these values.

\subsection{Question 1: the method of the DM}
\label{sec:qmethod}

We report the share of DMs for whom the true method is the most probable one, the mean probability given to each method, and the rank of the true method with the set of plausible methods (Section~\ref{sec:elicited}).
Counting only the DMs whose method comes first ignores that two methods with close probabilities are both possible.

\begin{figure}[H]
\centering
\includegraphics[width=\textwidth]{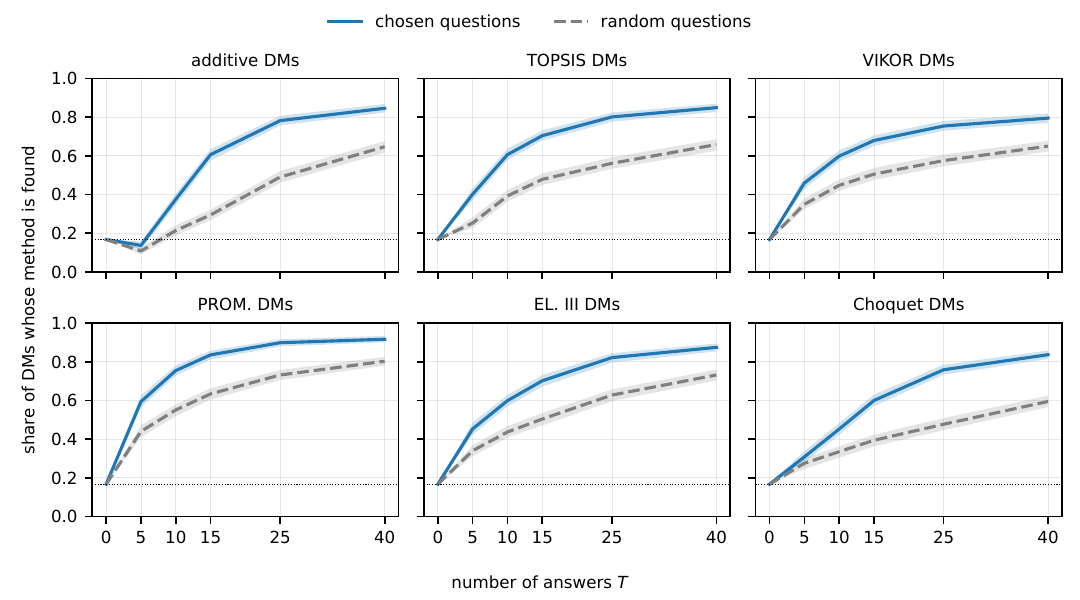}
\caption{Share of DMs whose method is the most probable one, for the DMs of each method, with chosen and with random questions.
Bands are $95\%$ bootstrap intervals.
The dotted line is the share obtained by chance.
With no answer the method probabilities are almost equal and the first method is arbitrary, so the curves start at the share of a choice at random.}
\label{fig:methodfound}
\end{figure}

\paragraph{Results}
Over the six methods, the true method is the most probable one for $56\%$ of the DMs after $10$ answers and for $80\%$ after $25$ (Figure~\ref{fig:methodfound}), where chance gives $17\%$.
The share depends on the method.
After $25$ answers it is $90\%$ for \Prom{} DMs, $82\%$ for \EIII{} DMs, $80\%$ for \Topsis{} DMs and between $75\%$ and $78\%$ for the DMs of the additive value function, \Vikor{} and the Choquet integral.
After $10$ answers it goes from $38\%$ for the additive value function and $45\%$ for the Choquet integral to $76\%$ for \Prom.

The true method is first or second for $76\%$ of the DMs after $10$ answers and for $92\%$ after $25$ (Table~\ref{tab:plausible}).
The set of plausible methods holds $2.78$ methods on average after $10$ answers and $1.66$ after $25$, and contains the true method for $89\%$ and $94\%$ of the DMs.
\begin{table}[H]
\centering
\small
\caption{Method of the DM as a function of $T$, with $95\%$ bootstrap intervals: share of DMs whose method is the most probable one, with random and with chosen questions, then, with chosen questions, share of DMs whose method is first or second, mean rank of the true method, and set of plausible methods (level $80\%$).}
\label{tab:plausible}
\adjustbox{max width=\textwidth}{\begin{tabular}{rcccccc}
\toprule
$T$ & Found, random (\%) & Found (\%) & First or second (\%) & Mean rank & Methods in the set & True method in it (\%) \\
\midrule
5 & 29 (28--31) & 39 (38--40) & 61 (60--62) & 2.41 (2.38--2.45) & 3.86 (3.84--3.89) & 88 (88--89) \\
10 & 40 (38--41) & 56 (55--58) & 76 (75--78) & 1.89 (1.86--1.92) & 2.78 (2.75--2.81) & 89 (88--90) \\
15 & 47 (46--48) & 69 (68--70) & 84 (83--85) & 1.61 (1.58--1.64) & 2.20 (2.17--2.23) & 91 (90--91) \\
25 & 58 (56--59) & 80 (79--81) & 92 (91--93) & 1.34 (1.32--1.36) & 1.66 (1.64--1.69) & 94 (93--94) \\
40 & 68 (67--69) & 85 (84--86) & 95 (94--95) & 1.23 (1.21--1.25) & 1.43 (1.41--1.45) & 95 (94--96) \\
\bottomrule
\end{tabular}
}
\end{table}

The mean probability given to the true method goes from $31$ to $65\%$ after $10$ answers to $57$ to $86\%$ after $25$ (Table~\ref{tab:probabilities}).
After $25$ answers a method receives on average $3$ to $9\%$ from the DMs who do not use it.
The outranking methods are well separated from the aggregation methods.
After $25$ answers the four aggregation methods receive $6\%$ in total from a \Prom{} DM and $17\%$ from an \EIII{} DM, and the two outranking methods receive $4$ to $8\%$ from a DM of an aggregation method.
For \Prom{} this is not obvious.
On a fixed performance table the net flow of \PII{} can be written $\phi(a) = \sum_j w_j \phi_j(x_j(a))$, with $\phi_j$ non-decreasing in $x_j$, so a \PII{} ranking of $A$ is also the ranking of an additive value function whose marginal value functions have breakpoints at the values observed in $A$.
The answers can separate the two methods because a \Prom{} DM compares the preference indices of the two alternatives, not their net flows (Section~\ref{sec:promdm}).
Among the aggregation methods the Choquet integral receives most of the misplaced probability, $11$ to $13\%$ from the DMs of the three others.
A Choquet integral with weak interactions is close to an additive value function with nearly linear marginal value functions, so part of this confusion is expected (Section~\ref{sec:posterior}).
\begin{table}[H]
\centering
\small
\caption{Mean probability (in $\%$) given to each method (column) for the DMs of each method (row), after $10$ answers (top) and $25$ answers (bottom).
``DM uses it'' repeats the diagonal.
``DM uses another'' is the mean of the other cells of the column.}
\label{tab:probabilities}
\adjustbox{max width=\textwidth}{\begin{tabular}{lrrrrrr}
\toprule
True method & Additive & \Topsis & \Vikor & \Prom & \EIII & Choquet \\
\midrule
Additive & \textbf{34} & 13 & 12 & 6 & 13 & 21 \\
\Topsis & 14 & \textbf{43} & 12 & 5 & 10 & 16 \\
\Vikor & 12 & 13 & \textbf{48} & 6 & 7 & 14 \\
\Prom & 6 & 5 & 6 & \textbf{65} & 11 & 7 \\
\EIII & 13 & 10 & 7 & 11 & \textbf{45} & 14 \\
Choquet & 21 & 16 & 14 & 6 & 13 & \textbf{31} \\
\midrule
DM uses it & 34 & 43 & 48 & 65 & 45 & 31 \\
DM uses another & 13 & 12 & 10 & 7 & 11 & 14 \\
\bottomrule
\end{tabular}
}

\medskip
\adjustbox{max width=\textwidth}{\begin{tabular}{lrrrrrr}
\toprule
True method & Additive & \Topsis & \Vikor & \Prom & \EIII & Choquet \\
\midrule
Additive & \textbf{73} & 5 & 5 & 1 & 3 & 12 \\
\Topsis & 6 & \textbf{70} & 7 & 1 & 4 & 11 \\
\Vikor & 5 & 8 & \textbf{70} & 2 & 2 & 13 \\
\Prom & 1 & 1 & 2 & \textbf{86} & 8 & 2 \\
\EIII & 4 & 4 & 3 & 9 & \textbf{75} & 6 \\
Choquet & 13 & 9 & 13 & 2 & 6 & \textbf{57} \\
\midrule
DM uses it & 73 & 70 & 70 & 86 & 75 & 57 \\
DM uses another & 6 & 5 & 6 & 3 & 5 & 9 \\
\bottomrule
\end{tabular}
}
\end{table}

\subsection{Question 2: a method consistent with the preferences of the DM}
\label{sec:qpreferences}

This test concerns the similarity of the preference structures, whatever the method and the parameters that produce them.
\MPFN{} is compared with the baselines of Table~\ref{tab:baselines}, that is without and with knowledge of the method of the DM.

\paragraph{Agreement between two preference structures}
\label{sec:tauRS}
The ranking of the elicited model on $A$ is compared with the ranking given by the true method and true parameters, without noise and without answering thresholds.
For \Prom{} DMs the reference ranking is that of \PII.
For \EIII{} DMs it is the partial ranking of the distillations, and the same holds for an elicited model that is \EIII.
A ranking, complete or partial, gives to each pair one relation among preference ($P$), inverse preference ($P^{-}$), indifference ($I$) and incomparability ($R$).
\citet{roy1993distance} define a distance $d(O_1,O_2)$ between two rankings as the sum over the $n(n-1)/2$ pairs of an elementary distance $\Delta$ between the two relations of the pair.
The elementary distance $\Delta$ is $0$ between two identical relations, $4$ between $P$ and $P^{-}$, $3$ between a preference and $R$, and $2$ in the other cases.

We turn the distance into a coefficient in $[-1,1]$:
\begin{equation}
\label{eq:tauRS}
\tau_{RS}(O_1,O_2) = 1 - \frac{d(O_1,O_2)}{n(n-1)} .
\end{equation}
For two complete rankings without ties it equals Kendall's $\tau$.
Two pairs that are both incomparable count as an agreement, so a model that declares many pairs incomparable can score well against a DM who does the same.

\paragraph{Comparison with the baselines}
For each method we compare $\tau_{RS}$ of \MPFN{} with that of baselines (b) and (c), which know the method of the DM and are therefore favoured.
Before the tests we set two levels for the difference with baseline (c): we expected it to stay below $0.02$, and a difference above $0.05$ after $10$ or $25$ answers would count against the approach.

Baseline (d) assumes one method for every DM.
We expected \MPFN{} to be above it when the assumed method is not the true one, and level with it otherwise (rows (d) of Table~\ref{tab:tau}).

\begin{figure}[H]
\centering
\includegraphics[width=\textwidth]{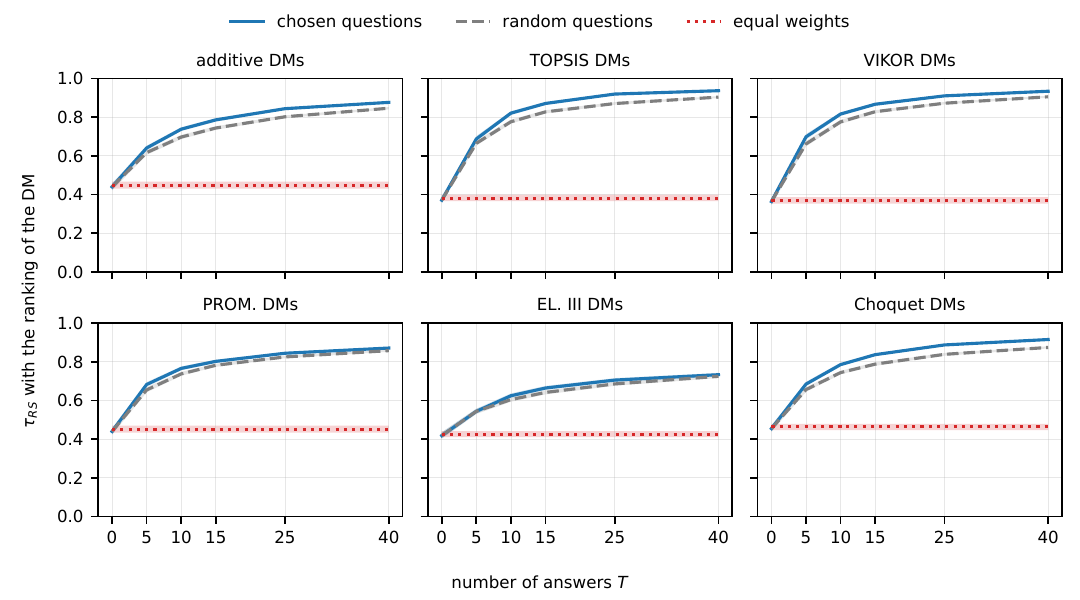}
\caption{Agreement $\tau_{RS}$ between the ranking of the elicited model and the ranking of the DM, with chosen and with random questions, and for a weighted sum with equal weights.
Bands are $95\%$ bootstrap intervals.}
\label{fig:ranking}
\end{figure}

\paragraph{Results}
On the whole test set, $\tau_{RS}$ of the elicited model is $0.76$ after $10$ answers and $0.85$ after $25$, against $0.42$ for equal weights (Figure~\ref{fig:ranking}).
It is highest for \Topsis{} DMs ($0.82$ and $0.92$), and lowest for \EIII{} DMs ($0.62$ and $0.71$), whose ranking is partial.

The baselines of types (c) and (d) were computed on $200$ DMs of each method, with the posterior obtained by sequential Monte Carlo (Section~\ref{sec:q5}).
\MPFN{} is $0.019$ below baseline (c) after $10$ answers ($95\%$ interval $0.015$ to $0.023$) and $0.007$ below it after $25$ ($0.005$ to $0.011$).
Both differences are below the $0.02$ that we expected, the first one only just.
Baseline (c) itself reaches only $0.61$ and $0.69$ on \EIII{} DMs, which indicates that the low agreement on these DMs comes from the information in the answers and not from the network.
On the DMs whose method is not the assumed one, \MPFN{} is above baseline (d) with \PII{} by $0.035$ after $10$ answers ($0.029$ to $0.042$) and by $0.063$ after $25$ ($0.057$ to $0.069$).
Against baseline (d) with the additive value function the differences are $0.013$ ($0.008$ to $0.018$) and $0.032$ ($0.028$ to $0.037$).
On the DMs of the assumed method, baseline (d) is baseline (c), and \MPFN{} is within $0.03$ of it.
Assuming one method for every DM costs most on \Vikor{} DMs when \PII{} is assumed ($0.10$ after $10$ answers and $0.12$ after $25$, against baseline (c)), and on \Prom{} DMs when the additive value function is assumed ($0.05$ at both).
\begin{table}[H]
\centering
\small
\caption{$\tau_{RS}$ of \MPFN{} and of the baselines of types (a), (c) and (d), on the $200$ DMs of each method for which baselines (c) and (d) were computed, after $10$ answers (top) and $25$ answers (bottom).
The last column gives the mean over these DMs with its $95\%$ bootstrap interval.
}
\label{tab:tau}
\adjustbox{max width=\textwidth}{\begin{tabular}{lrrrrrrc}
\toprule
Approach & Additive & \Topsis & \Vikor & \Prom & \EIII & Choquet & All \\
\midrule
\MPFN & 0.73 & 0.83 & 0.84 & 0.76 & 0.59 & 0.79 & 0.76 (0.75--0.77) \\
(a) no elicitation & 0.45 & 0.40 & 0.36 & 0.47 & 0.40 & 0.45 & 0.42 (0.41--0.44) \\
(c) method known & 0.75 & 0.84 & 0.85 & 0.78 & 0.61 & 0.82 & 0.78 (0.77--0.78) \\
(d) \PII{} assumed & 0.71 & 0.78 & 0.75 & 0.78 & 0.59 & 0.77 & 0.73 (0.72--0.74) \\
(d) additive assumed & 0.75 & 0.81 & 0.82 & 0.73 & 0.59 & 0.80 & 0.75 (0.74--0.76) \\
\bottomrule
\end{tabular}
}

\medskip
\adjustbox{max width=\textwidth}{\begin{tabular}{lrrrrrrc}
\toprule
Approach & Additive & \Topsis & \Vikor & \Prom & \EIII & Choquet & All \\
\midrule
\MPFN & 0.84 & 0.92 & 0.91 & 0.84 & 0.69 & 0.88 & 0.85 (0.84--0.86) \\
(a) no elicitation & 0.45 & 0.40 & 0.36 & 0.47 & 0.40 & 0.45 & 0.42 (0.41--0.44) \\
(c) method known & 0.85 & 0.93 & 0.92 & 0.84 & 0.69 & 0.90 & 0.86 (0.85--0.86) \\
(d) \PII{} assumed & 0.78 & 0.87 & 0.80 & 0.84 & 0.65 & 0.84 & 0.80 (0.79--0.80) \\
(d) additive assumed & 0.85 & 0.90 & 0.88 & 0.79 & 0.65 & 0.87 & 0.82 (0.81--0.83) \\
\bottomrule
\end{tabular}
}
\end{table}

\begin{figure}[H]
\centering
\includegraphics[width=\textwidth]{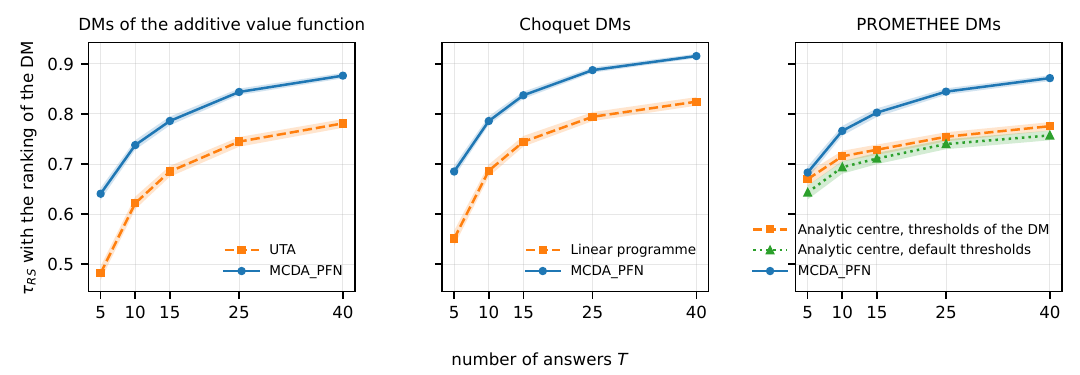}
\caption{$\tau_{RS}$ of the classical baselines of type (b) and of \MPFN{} as a function of $T$, on the DMs of the additive value function, on the Choquet DMs and on the \Prom{} DMs, $1000$ DMs each, with $95\%$ bootstrap intervals.
The baselines receive the answered questions of \MPFN{} and know the method of the DM.}
\label{fig:classical}
\end{figure}

The classical baselines are below \MPFN{} although they know the method (Figure~\ref{fig:classical}).
On the DMs of the additive value function, UTA reaches $0.62$ after $10$ answers and $0.74$ after $25$, against $0.74$ and $0.84$ for \MPFN.
On the Choquet DMs, the linear programme reaches $0.69$ and $0.79$, against $0.79$ and $0.89$.
On \Prom{} DMs, the classical baseline takes as weights the analytic centre of the weight vectors compatible with the answers (Section~\ref{sec:procedure}).
With the thresholds of the DM it reaches $0.72$ and $0.75$, and with default thresholds $0.69$ and $0.74$, against $0.77$ and $0.84$ for \MPFN.
The analytic centre was designed for answers without noise, and the answers here are noisy.

\subsection{Question 3: the parameters of the DM}
\label{sec:q3}

The parameters returned for a method can be compared with those of the DM only when the DM follows that method.
This question is therefore asked on the tasks where the most probable method is the true one.
We report the error of the mean of each histogram, the length of its central $90\%$ interval, and the share of true values inside this interval.
\begin{table}[H]
\centering
\small
\caption{Parameters per criterion of the true method, on the DMs whose method is the most probable one (column ``DMs''), after $10$ answers (top) and $25$ answers (bottom): mean absolute error of the mean of the histogram and length of its central $90\%$ interval, both as fractions of the support, and share of true values inside the interval (in $\%$).
The weights are the Shapley values for the Choquet integral.
The other parameters are the marginal values of the additive value function and the thresholds of \Prom{} and \EIII.}
\label{tab:parameters}
\adjustbox{max width=\textwidth}{\begin{tabular}{lrrrrrrr}
\toprule
 & & \multicolumn{3}{c}{Weights} & \multicolumn{3}{c}{Other parameters} \\
\cmidrule(lr){3-5}\cmidrule(lr){6-8}
True method & DMs & Error & Length & Inside (\%) & Error & Length & Inside (\%) \\
\midrule
Additive & 375 & 0.06 & 0.26 & 95 & 0.14 & 0.59 & 92 \\
\Topsis & 606 & 0.04 & 0.18 & 95 & -- & -- & -- \\
\Vikor & 598 & 0.05 & 0.21 & 95 & -- & -- & -- \\
\Prom & 755 & 0.06 & 0.27 & 95 & 0.23 & 0.77 & 95 \\
\EIII & 599 & 0.08 & 0.37 & 94 & 0.20 & 0.74 & 92 \\
Choquet & 452 & 0.05 & 0.20 & 94 & -- & -- & -- \\
\midrule
All & 3385 & 0.06 & 0.25 & 95 & 0.20 & 0.72 & 93 \\
\bottomrule
\end{tabular}
}

\medskip
\adjustbox{max width=\textwidth}{\begin{tabular}{lrrrrrrr}
\toprule
 & & \multicolumn{3}{c}{Weights} & \multicolumn{3}{c}{Other parameters} \\
\cmidrule(lr){3-5}\cmidrule(lr){6-8}
True method & DMs & Error & Length & Inside (\%) & Error & Length & Inside (\%) \\
\midrule
Additive & 782 & 0.04 & 0.17 & 95 & 0.13 & 0.53 & 93 \\
\Topsis & 801 & 0.02 & 0.12 & 96 & -- & -- & -- \\
\Vikor & 754 & 0.03 & 0.15 & 95 & -- & -- & -- \\
\Prom & 899 & 0.05 & 0.21 & 94 & 0.20 & 0.68 & 95 \\
\EIII & 822 & 0.06 & 0.28 & 94 & 0.18 & 0.68 & 92 \\
Choquet & 759 & 0.03 & 0.13 & 95 & -- & -- & -- \\
\midrule
All & 4817 & 0.04 & 0.18 & 95 & 0.17 & 0.63 & 93 \\
\bottomrule
\end{tabular}
}
\end{table}

\paragraph{Results}
The answers inform the weights and the Shapley values most (Table~\ref{tab:parameters}).
Their mean error is $0.06$ after $10$ answers and $0.04$ after $25$, against $0.13$ with no answer, and the $90\%$ interval has a length of $0.25$ and $0.18$, against $0.51$.
The weights of \EIII{} are the least precise ($0.08$ and $0.06$).
The other parameters are much less determined.
Their $90\%$ interval still covers $0.72$ of the support after $10$ answers and $0.63$ after $25$, with an error of $0.20$ and $0.17$.
The intervals are conservative in both cases: they contain the true value for $92$ to $96\%$ of the parameters, for a nominal $90\%$.
The compromise parameter $v$ of \Vikor{} and the interactions of the Choquet integral are not defined per criterion and are not in the table.
With random questions and on all DMs, their histograms keep $0.58$ and $0.80$ of their initial width after $25$ answers.
On all DMs, including those whose method is not found, the errors and the lengths change by at most $0.01$.

\subsection{Question A: are the outputs the posterior?}
\label{sec:q5}

The outputs of the network are the posteriors of Equations~\eqref{eq:postmethod} and~\eqref{eq:postparam} only if the network is large enough and training has found the minimiser of the loss (Section~\ref{sec:pfntraining}).
We test both by comparison with a posterior computed by sequential Monte Carlo on the same tasks, with $20\,000$ particles per method, on $200$ DMs of each method (Section~S3).
It is the posterior of the model without the permuted answers of Section~\ref{sec:tasks}.
After $10$ answers the network and this posterior have the same most probable method for $92\%$ of the DMs, the posterior finds the true method for $58\%$ of the DMs and the network for $57\%$, and the mean divergence $\KL$ from the posterior to the network is $0.020$.
After $25$ answers they have the same most probable method for $94\%$ of the DMs, the posterior finds the true method for $80\%$ and the network for $81\%$, and the divergence is $0.041$.
The share of methods found is therefore that of the posterior at both numbers of answers, which suggests that it is limited by the information in the answers and not by the training of the network.
On $80$ DMs of each method, two runs of sequential Monte Carlo with different random seeds have the same most probable method for $94\%$ of the DMs after $10$ answers and for $92\%$ after $25$, so the network agrees with the posterior as closely as two computations of the posterior agree with each other.

\subsection{Question B: decision makers outside the model}
\label{sec:outside}

The DMs of the tests above follow the model of Section~\ref{sec:dm}.
We write $\widetilde{\text{DM}}$ for a simulated DM who does not.
For such a DM the outputs of the network are not a posterior, and the test is whether the elicited model still reproduces the preferences.
We report $\tau_{RS}$ and the largest of the method probabilities for the following kinds of $\widetilde{\text{DM}}$, with $840$ DMs of each kind (Table~\ref{tab:outside}), except for the last kind, which is reported in the text.
\begin{itemize}
\item \emph{A variant of a method of the set.} A \Prom{} $\widetilde{\text{DM}}$ uses the level or the Gaussian preference function on every criterion, which the set does not contain (Section~\ref{sec:promdm}).
\item \emph{A method that the network has not seen.} The $\widetilde{\text{DM}}$ follows a lexicographic order of the criteria, with an indifference threshold on each criterion, uniform on $[0, 0.1]$. The first criterion on which the two alternatives differ by more than its threshold decides, and the DM perceives the differences with a Gaussian error.
\item \emph{Another noise.} DMs of Section~\ref{sec:dm} without noise, and with a noise level of $0.8$ times the spread, twice the largest level of training.
\item \emph{Answers without meaning.} DMs of Section~\ref{sec:dm} whose answers are permuted at random between the questions.
\item \emph{Two answers only.} The $6000$ DMs of the test set, with the same noise, when only the answers ``$a$'' and ``$b$'' are offered: they answer with the alternative that they perceive as the better one.
\end{itemize}
The first row of the table gives, for comparison, DMs of the model drawn in the same way.
Answers of real DMs are not covered by these tests.
\begin{table}[H]
\centering
\small
\caption{DMs outside the model: $\tau_{RS}$ with the ranking of the DM, for a weighted sum with equal weights and for the elicited model after $10$ and $25$ answers, and mean of the largest method probability.
With six methods the largest probability is $0.17$ when no method is favoured.}
\label{tab:outside}
\adjustbox{max width=\textwidth}{\begin{tabular}{lrrrrrr}
\toprule
 & & \multicolumn{3}{c}{$\tau_{RS}$} & \multicolumn{2}{c}{Largest probability} \\
Kind of DM & DMs & Equal weights & $T = 10$ & $T = 25$ & $T = 10$ & $T = 25$ \\
\midrule
DMs of the model & 840 & 0.42 & 0.76 & 0.86 & 0.53 & 0.78 \\
No noise & 840 & 0.42 & 0.79 & 0.87 & 0.55 & 0.84 \\
More noise than in training & 840 & 0.42 & 0.54 & 0.58 & 0.40 & 0.40 \\
\Prom, level function & 840 & 0.47 & 0.76 & 0.83 & 0.54 & 0.72 \\
\Prom, Gaussian function & 840 & 0.48 & 0.78 & 0.84 & 0.48 & 0.65 \\
Lexicographic order & 840 & 0.28 & 0.87 & 0.90 & 0.47 & 0.56 \\
Permuted answers & 840 & 0.44 & 0.38 & 0.41 & 0.33 & 0.25 \\
\bottomrule
\end{tabular}
}
\end{table}

\paragraph{Results}
The elicited model reproduces the preferences of the two \Prom{} variants and of the lexicographic DMs about as well as those of the DMs of the model.
After $25$ answers $\tau_{RS}$ is $0.83$ and $0.84$ for the level and Gaussian functions and $0.90$ for the lexicographic order, against $0.86$ inside the model.
For the lexicographic DMs the network is less sure of the method than inside the model (largest probability $0.56$ against $0.78$ after $25$ answers), and it gives the highest mean probability to \Prom{} ($0.32$).
Without noise the results are slightly better than inside the model.
With permuted answers the probabilities return towards equal values as the answers accumulate: the largest one is $0.33$ after $10$ answers and $0.25$ after $25$.
The network then does not designate a method, which is the behaviour sought by the permuted answers of training (Section~\ref{sec:tasks}), and $\tau_{RS}$ does not rise above the level of equal weights.
With twice the largest noise of training the results degrade.
The agreement is $0.54$ after $10$ answers and $0.58$ after $25$, and the largest probability stays at $0.40$.
When only ``$a$'' and ``$b$'' are offered, the method is found for $40\%$ of the DMs after $10$ answers and $56\%$ after $25$, against $56\%$ and $80\%$ with the four answers.
The loss after $25$ answers is small for \Prom{} DMs ($85\%$ against $90\%$) and large for \Topsis{} and Choquet DMs ($44\%$ and $39\%$ against $80\%$ and $76\%$).
The rankings suffer less: $\tau_{RS}$ is $0.72$ and $0.80$, against $0.76$ and $0.85$.
The answers ``indifferent'' and ``I cannot compare'' thus inform mostly on the method, and the four answers should be offered whenever possible.
Four cases are not tested: \Topsis{} with the vector normalisation, \EIII{} with thresholds that depend on the value of the criterion, a network trained without one of the methods, and performance tables of published case studies.

\subsection{Question C: the choice of the questions}
\label{sec:qquestions}

One test compares the chosen questions with random ones, on the same DMs (Table~\ref{tab:plausible}).
Another compares the setting used in the other tests with four other ways of choosing the questions (Table~\ref{tab:rules}).
\begin{table}[H]
\centering
\small
\caption{Ways of choosing the questions, on the $6000$ DMs of the test set, after $10$ and $25$ answers: share of DMs whose method is the most probable one, number of methods in the set of plausible methods, $\tau_{RS}$ of the elicited model, and mean absolute error on the weights of the true method.
``Target both'' measures the information about the method and its parameters together.}
\label{tab:rules}
\adjustbox{max width=\textwidth}{\begin{tabular}{lrrrrrrrr}
\toprule
 & \multicolumn{4}{c}{$T = 10$} & \multicolumn{4}{c}{$T = 25$} \\
Question rule & Found (\%) & Set & $\tau_{RS}$ & Error & Found (\%) & Set & $\tau_{RS}$ & Error \\
\midrule
Random pairs of the table & 40 & 3.76 & 0.72 & 0.066 & 58 & 2.56 & 0.82 & 0.048 \\
Chosen pairs of the table, target method & 56 & 2.78 & 0.76 & 0.057 & 80 & 1.66 & 0.85 & 0.039 \\
Chosen pairs of the table, target both & 53 & 3.05 & 0.79 & 0.050 & 77 & 1.85 & 0.87 & 0.036 \\
Constructed alternatives, target method & 61 & 2.59 & 0.74 & 0.055 & 86 & 1.43 & 0.84 & 0.036 \\
Constructed alternatives, target both & 57 & 2.84 & 0.78 & 0.045 & 84 & 1.59 & 0.86 & 0.031 \\
\bottomrule
\end{tabular}
}
\end{table}

\paragraph{Results}
With chosen questions the method of the DM is the most probable one for $56\%$ of the DMs after $10$ answers and for $80\%$ after $25$, against $40\%$ and $58\%$ with random questions (Table~\ref{tab:plausible}).
The differences are $17$ points ($95\%$ interval $15$ to $18$) and $23$ points ($21$ to $24$).
The agreement $\tau_{RS}$ of the elicited model goes from $0.72$ to $0.76$ after $10$ answers and from $0.82$ to $0.85$ after $25$ (Table~\ref{tab:rules}).
Fifteen chosen questions find the method about as often as $40$ random ones ($69\%$ against $68\%$).

The other ways of choosing the questions move these numbers in the expected directions (Table~\ref{tab:rules}).
Measuring the information about the method and its parameters together finds the method a little less often ($53\%$ and $77\%$ with the pairs of $A$) and gives better rankings ($\tau_{RS}$ of $0.79$ and $0.87$) and better weights.
Constructed alternatives, with $2000$ candidate pairs at each question and the method as target, find the method more often than the pairs of $A$, for $61\%$ of the DMs after $10$ answers and for $86\%$ after $25$, with a slightly lower $\tau_{RS}$ ($0.74$ and $0.84$).
With the target ``both'' they find it for $57\%$ and $84\%$ of the DMs, with a $\tau_{RS}$ of $0.78$ and $0.86$ and the lowest error on the weights of the table ($0.045$ and $0.031$).
In every row $\tau_{RS}$ is measured on the alternatives of $A$, also when the questions are about constructed alternatives.

\subsection{An example with the answers of a real person}
\label{sec:example}

\citet{jiang2025response} asked $102$ students to compare real phone contracts described on six criteria, and publish the answers of one participant to $30$ pairwise questions on ten of these contracts (Table~\ref{tab:examplecontracts}).
The authors built the questions among the pairs without strict dominance, and every published answer is a strict preference.
One question appears twice with the same answer, which leaves $29$ answered questions.
We give them to the network in the order of the published table.
The participant cannot be asked again, so the example is restricted to these questions and the network does not choose them.
The article also reports five answers of the participant on five other contracts, which we do not use: the elicited model is meant for the set $A$ on which the DM was questioned.

\begin{table}[H]
\centering
\small
\caption{The ten phone contracts of the example \citep[first ten rows of Table~2]{jiang2025response}.
Calls and data are to be maximised, the four other criteria to be minimised.}
\label{tab:examplecontracts}
\begin{tabular}{@{}lrrrrrr@{}}
\toprule
 & Calls & Data & Overage call fee & Overage data fee & Monthly fee & Deposit \\
 & (min) & (GB) & (RMB/min) & (RMB/GB) & (RMB) & (RMB) \\
\midrule
$a_1$ & 150 & 15 & 0.19 & 3 & 79 & 100 \\
$a_2$ & 50 & 3 & 0.25 & 10 & 29 & 200 \\
$a_3$ & 700 & 40 & 0.13 & 3 & 169 & 0 \\
$a_4$ & 1000 & 60 & 0.10 & 3 & 199 & 0 \\
$a_5$ & 500 & 30 & 0.16 & 3 & 129 & 0 \\
$a_6$ & 50 & 5 & 0.23 & 10 & 39 & 150 \\
$a_7$ & 100 & 10 & 0.21 & 5 & 59 & 100 \\
$a_8$ & 0 & 15 & 0.23 & 5 & 39 & 200 \\
$a_9$ & 200 & 20 & 0.18 & 5 & 99 & 200 \\
$a_{10}$ & 300 & 20 & 0.15 & 3 & 119 & 0 \\
\bottomrule
\end{tabular}
\end{table}

\begin{figure}[H]
\centering
\includegraphics[width=\textwidth]{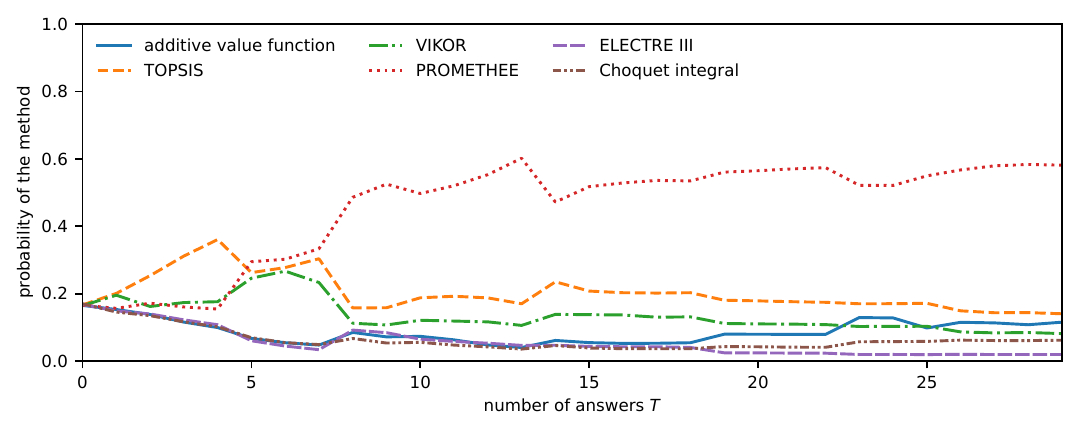}
\caption{Probability of each method for the participant, as a function of the number of answers.}
\label{fig:exampleprobabilities}
\end{figure}

The first answers are $a_8 \succ a_3$, $a_2 \succ a_9$ and $a_7 \succ a_3$: the participant prefers the cheaper contract.
Figure~\ref{fig:exampleprobabilities} gives the probability of each method after each answer.
\Prom{} is the most probable method from $5$ answers on, with a probability of $0.50$ after $10$ answers and of $0.58$ after $29$.
The set of plausible methods holds \Prom, \Topsis{} and \Vikor{} after $25$ answers, and \Prom, \Topsis{} and the additive value function after $29$ (Section~\ref{sec:elicited}).

\begin{figure}[H]
\centering
\includegraphics[width=\textwidth]{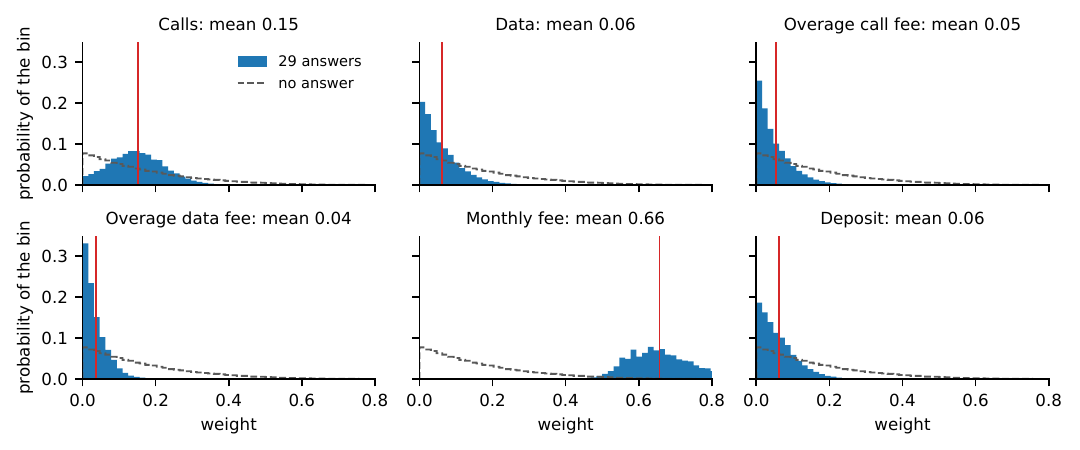}
\caption{Histograms of the weights of \Prom{} for the participant, with no answer (dashed line) and after $29$ answers (blue).
The red line is the mean after $29$ answers.}
\label{fig:exampleweights}
\end{figure}

After $29$ answers the elicited model is \Prom.
Figure~\ref{fig:exampleweights} shows the histograms of its weights.
With no answer the six histograms are the same.
After $29$ answers the histogram of the monthly fee is narrow, with a mean of $0.66$ and a $90\%$ interval from $0.53$ to $0.81$, and those of the data, of the two overage fees and of the deposit are close to zero.

Table~\ref{tab:examplemodel} gives the elicited model, with the means of the weights rescaled to sum to one (Section~\ref{sec:elicited}), and its \PII{} ranking.
The thresholds are much less determined than the weights, as for the simulated DMs (Section~\ref{sec:q3}).
The three cheapest contracts $a_2$, $a_6$ and $a_8$ come first, with close net flows, and the two most expensive ones $a_3$ and $a_4$ come last.
The ranking orders the $29$ pairs as the participant did.
The analyst can run and discuss this model with the DM, and compare its ranking with that of \Topsis, the second method of the set of plausible methods.
This example shows the use of the network on one participant, and is not an assessment on real DMs.

\begin{table}[H]
\centering
\small
\caption{Elicited model after $29$ answers: parameters of \Prom{} per criterion, with the thresholds in the unit of the criterion, and \PII{} ranking of the contracts with their net flows.}
\label{tab:examplemodel}
\begin{tabular}{@{}lccc@{}}
\toprule
Criterion & Weight & $q_j$ & $p_j$ \\
\midrule
Calls (min) & 0.15 & 23 & 92 \\
Data (GB) & 0.06 & 5.3 & 22.6 \\
Overage call fee (RMB/min) & 0.05 & 0.015 & 0.063 \\
Overage data fee (RMB/GB) & 0.04 & 0.5 & 2.2 \\
Monthly fee (RMB) & 0.64 & 8.4 & 38 \\
Deposit (RMB) & 0.06 & 15 & 66 \\
\bottomrule
\end{tabular}

\medskip
\begin{tabular}{@{}lcccccccccc@{}}
\toprule
Rank & 1 & 2 & 3 & 4 & 5 & 6 & 7 & 8 & 9 & 10 \\
\midrule
Contract & $a_2$ & $a_6$ & $a_8$ & $a_7$ & $a_1$ & $a_5$ & $a_{10}$ & $a_9$ & $a_3$ & $a_4$ \\
Net flow & 0.24 & 0.24 & 0.23 & 0.17 & 0.05 & $-0.09$ & $-0.11$ & $-0.14$ & $-0.27$ & $-0.31$ \\
\bottomrule
\end{tabular}
\end{table}

\section{Conclusion}
\label{sec:conclusion}

One network, trained once on simulated DMs, infers a multi-criteria method and its parameters from pairwise answers.
With questions chosen for their information on the method, the most probable method is the true one for $56\%$ of the simulated DMs after $10$ answers and for $80\%$ after $25$.
The posterior computed by sequential Monte Carlo finds the method as often, which suggests that more training would not raise these shares.
After $10$ answers the output is therefore better read as a short list of methods than as one method.
The ranking of the elicited model is close to the one obtained when the true method is known, and it is closer to the DM than the ranking obtained when one method is assumed for every DM.
The answers inform the weights most (mean error of $0.06$ after $10$ answers and $0.04$ after $25$), and the thresholds much less.

Every DM of the evaluation is simulated, the DMs outside the model of Section~\ref{sec:outside} included.
In the constructive view of MCDA, the preferences of a DM do not pre-exist and are built during the decision process~\citep{hullermeier2024part2}.
A real DM therefore has no true method with which the elicited one could be compared, and only simulated DMs allow the measures of Section~\ref{sec:evaluation}.
They show that when a DM answers as one of the methods does, the network finds that method as often as the posterior.
Whether real DMs accept the elicited model as a description of their preferences remains to be studied.
The set has six methods with fixed variants, and another method or variant requires a new training.
The method probabilities depend on the priors of Section~\ref{sec:dm}, which were set by the author and not estimated from real DMs: a method whose prior gives more mass to the parameters that explain the answers is favoured (Section~\ref{sec:posterior}).
The method probabilities sum to one, so the network cannot say that none of the six methods fits the DM, although its probabilities flatten when the answers carry no meaning.
The parameter distributions are marginals, without the dependencies between parameters.
The agreement on the partial rankings of \EIII{} stays low, for the network and for the posterior.

Future work starts with a study with real DMs, in which the network runs next to the procedure chosen by the analyst.
The set of methods can be enlarged, with other variants of the six methods and with sorting methods.
Other kinds of questions, such as the choice of the best of several alternatives or a partial ranking, could be given to the network as such and not as pairwise comparisons.
A network that returns the likelihood of each method could say that none of them explains the answers, as the regularised output of \citet{radev2021comparison} does for model comparison.

\section*{CRediT authorship contribution statement}
\textbf{Gilles Dejaegere:} Conceptualization, Methodology, Software, Validation, Formal analysis, Investigation, Writing -- original draft, Writing -- review \& editing, Visualization.

\section*{Declaration of competing interest}
The author declares no known competing financial interests or personal relationships that could have appeared to influence the work reported in this paper.

\section*{Funding}
This research did not receive any specific grant from funding agencies in the public, commercial, or not-for-profit sectors.

\section*{Data availability}
Every task, training run and evaluation is determined by a recorded random seed.
The test sets are stored as files, because the same seed need not give the same draws on different hardware.
The library \texttt{mcda-pfn}, with the trained network, is available at \url{https://gitlab.ulb.be/smg/mcda-pfn} and on PyPI.
The code of the experiments and the stored test sets are available at \url{https://gitlab.ulb.be/smg/mcda-pfn-paper}.

\section*{Declaration of generative AI and AI-assisted technologies in the manuscript preparation process}
During the preparation of this work the author used Claude (Anthropic) to generate the code and to help with the revision of the text.
After using this tool, the author reviewed and edited the content as needed and takes full responsibility for the content of the published article.

\section*{Acknowledgements}
Computational resources have been provided by the Consortium des \'Equipements de Calcul Intensif (C\'ECI), funded by the Fonds de la Recherche Scientifique de Belgique (F.R.S.-FNRS) under Grant No.~2.5020.11 and by the Walloon Region.

\bibliographystyle{elsarticle-harv}
\bibliography{references}

\begin{thebibliography}{55}
\expandafter\ifx\csname natexlab\endcsname\relax\def\natexlab#1{#1}\fi
\providecommand{\url}[1]{\texttt{#1}}
\providecommand{\href}[2]{#2}
\providecommand{\path}[1]{#1}
\providecommand{\DOIprefix}{doi:}
\providecommand{\ArXivprefix}{arXiv:}
\providecommand{\URLprefix}{URL: }
\providecommand{\Pubmedprefix}{pmid:}
\providecommand{\doi}[1]{\href{http://dx.doi.org/#1}{\path{#1}}}
\providecommand{\Pubmed}[1]{\href{pmid:#1}{\path{#1}}}
\providecommand{\bibinfo}[2]{#2}
\ifx\xfnm\relax \def\xfnm[#1]{\unskip,\space#1}\fi
\bibitem[{Arcidiacono et~al.(2021)Arcidiacono, Corrente and
  Greco}]{arcidiacono2020sorting}
\bibinfo{author}{Arcidiacono, S.G.}, \bibinfo{author}{Corrente, S.},
  \bibinfo{author}{Greco, S.}, \bibinfo{year}{2021}.
\newblock \bibinfo{title}{Robust stochastic sorting with interacting criteria
  hierarchically structured}.
\newblock \bibinfo{journal}{European Journal of Operational Research}
  \bibinfo{volume}{292}, \bibinfo{pages}{735--754}.
\newblock \DOIprefix\doi{10.1016/j.ejor.2020.11.024}.
\bibitem[{Behzadian et~al.(2010)Behzadian, Kazemzadeh, Albadvi and
  Aghdasi}]{behzadian2010promethee}
\bibinfo{author}{Behzadian, M.}, \bibinfo{author}{Kazemzadeh, R.B.},
  \bibinfo{author}{Albadvi, A.}, \bibinfo{author}{Aghdasi, M.},
  \bibinfo{year}{2010}.
\newblock \bibinfo{title}{{PROMETHEE}: A comprehensive literature review on
  methodologies and applications}.
\newblock \bibinfo{journal}{European Journal of Operational Research}
  \bibinfo{volume}{200}, \bibinfo{pages}{198--215}.
\newblock \DOIprefix\doi{10.1016/j.ejor.2009.01.021}.
\bibitem[{Bourdache et~al.(2019)Bourdache, Perny and
  Spanjaard}]{bourdache2019incremental}
\bibinfo{author}{Bourdache, N.}, \bibinfo{author}{Perny, P.},
  \bibinfo{author}{Spanjaard, O.}, \bibinfo{year}{2019}.
\newblock \bibinfo{title}{Incremental elicitation of rank-dependent aggregation
  functions based on {B}ayesian linear regression}, in:
  \bibinfo{booktitle}{Proceedings of the Twenty-Eighth International Joint
  Conference on Artificial Intelligence (IJCAI-19)}, pp.
  \bibinfo{pages}{2023--2029}.
\newblock \DOIprefix\doi{10.24963/ijcai.2019/280}.
\bibitem[{Brans and De~Smet(2016)}]{brans2016promethee}
\bibinfo{author}{Brans, J.P.}, \bibinfo{author}{De~Smet, Y.},
  \bibinfo{year}{2016}.
\newblock \bibinfo{title}{{PROMETHEE} methods}, in: \bibinfo{editor}{Greco,
  S.}, \bibinfo{editor}{Ehrgott, M.}, \bibinfo{editor}{Figueira, J.R.} (Eds.),
  \bibinfo{booktitle}{Multiple Criteria Decision Analysis: State of the Art
  Surveys}. \bibinfo{publisher}{Springer}, \bibinfo{address}{New York, NY}, pp.
  \bibinfo{pages}{187--219}.
\newblock \DOIprefix\doi{10.1007/978-1-4939-3094-4_6}.
\bibitem[{Bresson et~al.(2020)Bresson, Cohen, H{\"u}llermeier, Labreuche and
  Sebag}]{bresson2020}
\bibinfo{author}{Bresson, R.}, \bibinfo{author}{Cohen, J.},
  \bibinfo{author}{H{\"u}llermeier, E.}, \bibinfo{author}{Labreuche, C.},
  \bibinfo{author}{Sebag, M.}, \bibinfo{year}{2020}.
\newblock \bibinfo{title}{Neural representation and learning of hierarchical
  2-additive {C}hoquet integrals}, in: \bibinfo{booktitle}{Proceedings of the
  Twenty-Ninth International Joint Conference on Artificial Intelligence
  (IJCAI-20)}, pp. \bibinfo{pages}{1984--1991}.
\newblock \DOIprefix\doi{10.24963/ijcai.2020/275}.
\bibitem[{Cavagnaro et~al.(2013)Cavagnaro, Gonzalez, Myung and
  Pitt}]{cavagnaro2013risky}
\bibinfo{author}{Cavagnaro, D.R.}, \bibinfo{author}{Gonzalez, R.},
  \bibinfo{author}{Myung, J.I.}, \bibinfo{author}{Pitt, M.A.},
  \bibinfo{year}{2013}.
\newblock \bibinfo{title}{Optimal decision stimuli for risky choice
  experiments: An adaptive approach}.
\newblock \bibinfo{journal}{Management Science} \bibinfo{volume}{59},
  \bibinfo{pages}{358--375}.
\newblock \DOIprefix\doi{10.1287/mnsc.1120.1558}.
\bibitem[{Cavagnaro et~al.(2010)Cavagnaro, Myung, Pitt and
  Kujala}]{cavagnaro2010ado}
\bibinfo{author}{Cavagnaro, D.R.}, \bibinfo{author}{Myung, J.I.},
  \bibinfo{author}{Pitt, M.A.}, \bibinfo{author}{Kujala, J.V.},
  \bibinfo{year}{2010}.
\newblock \bibinfo{title}{Adaptive design optimization: A mutual
  information-based approach to model discrimination in cognitive science}.
\newblock \bibinfo{journal}{Neural Computation} \bibinfo{volume}{22},
  \bibinfo{pages}{887--905}.
\newblock \DOIprefix\doi{10.1162/neco.2009.02-09-959}.
\bibitem[{Chang et~al.(2025)Chang, Loka, Huang, Remes, Kaski and
  Acerbi}]{chang2025ace}
\bibinfo{author}{Chang, P.E.}, \bibinfo{author}{Loka, N.},
  \bibinfo{author}{Huang, D.}, \bibinfo{author}{Remes, U.},
  \bibinfo{author}{Kaski, S.}, \bibinfo{author}{Acerbi, L.},
  \bibinfo{year}{2025}.
\newblock \bibinfo{title}{Amortized probabilistic conditioning for
  optimization, simulation and inference}, in:
  \bibinfo{booktitle}{International Conference on Artificial Intelligence and
  Statistics}.
\newblock \href{http://arxiv.org/abs/2410.15320}{{\tt arXiv:2410.15320}}.
\bibitem[{Cinelli et~al.(2022)Cinelli, Kadzi{\'n}ski, Miebs, Gonzalez and
  S{\l}owi{\'n}ski}]{cinelli2022mcdamss}
\bibinfo{author}{Cinelli, M.}, \bibinfo{author}{Kadzi{\'n}ski, M.},
  \bibinfo{author}{Miebs, G.}, \bibinfo{author}{Gonzalez, M.},
  \bibinfo{author}{S{\l}owi{\'n}ski, R.}, \bibinfo{year}{2022}.
\newblock \bibinfo{title}{Recommending multiple criteria decision analysis
  methods with a new taxonomy-based decision support system}.
\newblock \bibinfo{journal}{European Journal of Operational Research}
  \bibinfo{volume}{302}, \bibinfo{pages}{633--651}.
\newblock \DOIprefix\doi{10.1016/j.ejor.2022.01.011}.
\bibitem[{Ciomek et~al.(2017)Ciomek, Kadzi{\'n}ski and
  Tervonen}]{ciomek2017heuristics}
\bibinfo{author}{Ciomek, K.}, \bibinfo{author}{Kadzi{\'n}ski, M.},
  \bibinfo{author}{Tervonen, T.}, \bibinfo{year}{2017}.
\newblock \bibinfo{title}{Heuristics for selecting pair-wise elicitation
  questions in multiple criteria choice problems}.
\newblock \bibinfo{journal}{European Journal of Operational Research}
  \bibinfo{volume}{262}, \bibinfo{pages}{693--707}.
\newblock \DOIprefix\doi{10.1016/j.ejor.2017.04.021}.
\bibitem[{Corrente et~al.(2014)Corrente, Figueira and Greco}]{corrente2014smaa}
\bibinfo{author}{Corrente, S.}, \bibinfo{author}{Figueira, J.R.},
  \bibinfo{author}{Greco, S.}, \bibinfo{year}{2014}.
\newblock \bibinfo{title}{The {SMAA-PROMETHEE} method}.
\newblock \bibinfo{journal}{European Journal of Operational Research}
  \bibinfo{volume}{239}, \bibinfo{pages}{514--522}.
\newblock \DOIprefix\doi{10.1016/j.ejor.2014.05.026}.
\bibitem[{Dejaegere(2026)}]{dejaegere2026ecosystem}
\bibinfo{author}{Dejaegere, G.}, \bibinfo{year}{2026}.
\newblock \bibinfo{title}{An extensible {Python} {MCDA} ecosystem, illustrated
  with {PROMETHEE}}.
\newblock \bibinfo{howpublished}{Presentation at the 28th International
  Conference on Multiple Criteria Decision Making (MCDM 2026), Wuppertal,
  Germany}.
\newblock \URLprefix
  \url{http://hdl.handle.net/2013/ULB-DIPOT:oai:dipot.ulb.ac.be:2013/418347}.
\bibitem[{Dejaegere and De~Smet(2023)}]{dejaegere2023gamma}
\bibinfo{author}{Dejaegere, G.}, \bibinfo{author}{De~Smet, Y.},
  \bibinfo{year}{2023}.
\newblock \bibinfo{title}{{PROMETHEE} $\gamma$: A new {PROMETHEE} based method
  for partial ranking based on valued coalitions of monocriterion net flow
  scores}.
\newblock \bibinfo{journal}{Journal of Multi-Criteria Decision Analysis}
  \bibinfo{volume}{30}, \bibinfo{pages}{147--160}.
\newblock \DOIprefix\doi{10.1002/mcda.1805}.
\bibitem[{Elsem{\"u}ller et~al.(2026)Elsem{\"u}ller, Schnuerch, B{\"u}rkner and
  Radev}]{elsemuller2023hierarchical}
\bibinfo{author}{Elsem{\"u}ller, L.}, \bibinfo{author}{Schnuerch, M.},
  \bibinfo{author}{B{\"u}rkner, P.C.}, \bibinfo{author}{Radev, S.T.},
  \bibinfo{year}{2026}.
\newblock \bibinfo{title}{A deep learning method for comparing {B}ayesian
  hierarchical models}.
\newblock \bibinfo{journal}{Psychological Methods} \bibinfo{volume}{31},
  \bibinfo{pages}{917--945}.
\newblock \DOIprefix\doi{10.1037/met0000645}.
\bibitem[{Eppe and De~Smet(2014)}]{eppe2014qeval}
\bibinfo{author}{Eppe, S.}, \bibinfo{author}{De~Smet, Y.},
  \bibinfo{year}{2014}.
\newblock \bibinfo{title}{An adaptive questioning procedure for eliciting
  {PROMETHEE II}'s weight parameters}.
\newblock \bibinfo{journal}{International Journal of Multicriteria Decision
  Making} \bibinfo{volume}{4}, \bibinfo{pages}{1--30}.
\newblock \DOIprefix\doi{10.1504/IJMCDM.2014.059961}.
\bibitem[{Eppe et~al.(2011)Eppe, De~Smet and St{\"u}tzle}]{eppe2011biobjective}
\bibinfo{author}{Eppe, S.}, \bibinfo{author}{De~Smet, Y.},
  \bibinfo{author}{St{\"u}tzle, T.}, \bibinfo{year}{2011}.
\newblock \bibinfo{title}{A bi-objective optimization model to eliciting
  decision maker's preferences for the {PROMETHEE II} method}, in:
  \bibinfo{booktitle}{Algorithmic Decision Theory (ADT 2011), LNCS 6992},
  \bibinfo{publisher}{Springer}. pp. \bibinfo{pages}{56--66}.
\newblock \DOIprefix\doi{10.1007/978-3-642-24873-3_5}.
\bibitem[{Figueira et~al.(2005)Figueira, Mousseau and
  Roy}]{figueira2005electre}
\bibinfo{author}{Figueira, J.}, \bibinfo{author}{Mousseau, V.},
  \bibinfo{author}{Roy, B.}, \bibinfo{year}{2005}.
\newblock \bibinfo{title}{{ELECTRE} methods}, in: \bibinfo{editor}{Figueira,
  J.}, \bibinfo{editor}{Greco, S.}, \bibinfo{editor}{Ehrgott, M.} (Eds.),
  \bibinfo{booktitle}{Multiple Criteria Decision Analysis: State of the Art
  Surveys}. \bibinfo{publisher}{Springer}.
\newblock \DOIprefix\doi{10.1007/0-387-23081-5_4}.
\bibitem[{Gilbert et~al.(2023)Gilbert, Ouaguenouni, {\"O}zt{\"u}rk and
  Spanjaard}]{gilbert2023hybrid}
\bibinfo{author}{Gilbert, H.}, \bibinfo{author}{Ouaguenouni, M.},
  \bibinfo{author}{{\"O}zt{\"u}rk, M.}, \bibinfo{author}{Spanjaard, O.},
  \bibinfo{year}{2023}.
\newblock \bibinfo{title}{A hybrid approach to preference learning with
  interaction terms}, in: \bibinfo{booktitle}{ECAI 2023, Frontiers in
  Artificial Intelligence and Applications 372}, \bibinfo{publisher}{IOS
  Press}. pp. \bibinfo{pages}{835--842}.
\newblock \DOIprefix\doi{10.3233/FAIA230351}.
\bibitem[{Govindan and Jepsen(2016)}]{govindan2016electre}
\bibinfo{author}{Govindan, K.}, \bibinfo{author}{Jepsen, M.B.},
  \bibinfo{year}{2016}.
\newblock \bibinfo{title}{{ELECTRE}: A comprehensive literature review on
  methodologies and applications}.
\newblock \bibinfo{journal}{European Journal of Operational Research}
  \bibinfo{volume}{250}, \bibinfo{pages}{1--29}.
\newblock \DOIprefix\doi{10.1016/j.ejor.2015.07.019}.
\bibitem[{Grabisch(1997)}]{grabisch1997kadditive}
\bibinfo{author}{Grabisch, M.}, \bibinfo{year}{1997}.
\newblock \bibinfo{title}{k-order additive discrete fuzzy measures and their
  representation}.
\newblock \bibinfo{journal}{Fuzzy Sets and Systems} \bibinfo{volume}{92},
  \bibinfo{pages}{167--189}.
\newblock \DOIprefix\doi{10.1016/S0165-0114(97)00168-1}.
\bibitem[{Greco et~al.(2011)Greco, Kadzi{\'n}ski, Mousseau and
  S{\l}owi{\'n}ski}]{greco2011electregkms}
\bibinfo{author}{Greco, S.}, \bibinfo{author}{Kadzi{\'n}ski, M.},
  \bibinfo{author}{Mousseau, V.}, \bibinfo{author}{S{\l}owi{\'n}ski, R.},
  \bibinfo{year}{2011}.
\newblock \bibinfo{title}{{ELECTRE}$^{\mathrm{gkms}}$: Robust ordinal
  regression for outranking methods}.
\newblock \bibinfo{journal}{European Journal of Operational Research}
  \bibinfo{volume}{214}, \bibinfo{pages}{118--135}.
\newblock \DOIprefix\doi{10.1016/j.ejor.2011.03.045}.
\bibitem[{Greco et~al.(2008)Greco, Mousseau and
  S{\l}owi{\'n}ski}]{greco2008utagms}
\bibinfo{author}{Greco, S.}, \bibinfo{author}{Mousseau, V.},
  \bibinfo{author}{S{\l}owi{\'n}ski, R.}, \bibinfo{year}{2008}.
\newblock \bibinfo{title}{Ordinal regression revisited: Multiple criteria
  ranking using a set of additive value functions}.
\newblock \bibinfo{journal}{European Journal of Operational Research}
  \bibinfo{volume}{191}, \bibinfo{pages}{416--436}.
\newblock \DOIprefix\doi{10.1016/j.ejor.2007.08.013}.
\bibitem[{Grillo et~al.(2025)Grillo, Kot{\l}owski and
  Kadzi{\'n}ski}]{grillo2025online}
\bibinfo{author}{Grillo, M.}, \bibinfo{author}{Kot{\l}owski, W.},
  \bibinfo{author}{Kadzi{\'n}ski, M.}, \bibinfo{year}{2025}.
\newblock \bibinfo{title}{Ordinal regression meets online learning: Interactive
  preference learning for multiple criteria choice and ranking with provable
  guarantees}.
\newblock \bibinfo{journal}{European Journal of Operational Research}
  \bibinfo{volume}{327}, \bibinfo{pages}{1003--1022}.
\newblock \DOIprefix\doi{10.1016/j.ejor.2025.05.045}.
\bibitem[{Hanne(1997)}]{hanne1997}
\bibinfo{author}{Hanne, T.}, \bibinfo{year}{1997}.
\newblock \bibinfo{title}{Decision support for {MCDM} that is neural
  network-based and can learn}, in: \bibinfo{editor}{Cl{\'i}maco, J.} (Ed.),
  \bibinfo{booktitle}{Multicriteria Analysis}. \bibinfo{publisher}{Springer},
  pp. \bibinfo{pages}{401--410}.
\newblock \DOIprefix\doi{10.1007/978-3-642-60667-0_38}.
\bibitem[{Houlsby et~al.(2011)Houlsby, Husz{\'a}r, Ghahramani and
  Lengyel}]{houlsby2011bald}
\bibinfo{author}{Houlsby, N.}, \bibinfo{author}{Husz{\'a}r, F.},
  \bibinfo{author}{Ghahramani, Z.}, \bibinfo{author}{Lengyel, M.},
  \bibinfo{year}{2011}.
\newblock \bibinfo{title}{{B}ayesian active learning for classification and
  preference learning}.
\newblock \href{http://arxiv.org/abs/1112.5745}{{\tt arXiv:1112.5745}}.
\bibitem[{Huang et~al.(2025)Huang, Wen, Bharti, Kaski and
  Acerbi}]{huang2025aline}
\bibinfo{author}{Huang, D.}, \bibinfo{author}{Wen, X.},
  \bibinfo{author}{Bharti, A.}, \bibinfo{author}{Kaski, S.},
  \bibinfo{author}{Acerbi, L.}, \bibinfo{year}{2025}.
\newblock \bibinfo{title}{{ALINE}: Joint amortization for {B}ayesian inference
  and active data acquisition}, in: \bibinfo{booktitle}{Advances in Neural
  Information Processing Systems}.
\newblock \href{http://arxiv.org/abs/2506.07259}{{\tt arXiv:2506.07259}}.
\bibitem[{H{\"u}llermeier and S{\l}owi{\'n}ski(2024)}]{hullermeier2024part2}
\bibinfo{author}{H{\"u}llermeier, E.}, \bibinfo{author}{S{\l}owi{\'n}ski, R.},
  \bibinfo{year}{2024}.
\newblock \bibinfo{title}{Preference learning and multiple criteria decision
  aiding: differences, commonalities, and synergies -- part {II}}.
\newblock \bibinfo{journal}{4OR} \bibinfo{volume}{22},
  \bibinfo{pages}{313--349}.
\newblock \DOIprefix\doi{10.1007/s10288-023-00561-5}.
\bibitem[{Jacquet-Lagr{\`e}ze and Siskos(1982)}]{jacquet1982uta}
\bibinfo{author}{Jacquet-Lagr{\`e}ze, E.}, \bibinfo{author}{Siskos, J.},
  \bibinfo{year}{1982}.
\newblock \bibinfo{title}{Assessing a set of additive utility functions for
  multicriteria decision-making, the uta method}.
\newblock \bibinfo{journal}{European Journal of Operational Research}
  \bibinfo{volume}{10}, \bibinfo{pages}{151--164}.
\newblock \DOIprefix\doi{10.1016/0377-2217(82)90155-2}.
\bibitem[{Jiang et~al.(2027)Jiang, Liu, Kadzi{\'n}ski, Liao and
  Dong}]{jiang2025response}
\bibinfo{author}{Jiang, J.}, \bibinfo{author}{Liu, J.},
  \bibinfo{author}{Kadzi{\'n}ski, M.}, \bibinfo{author}{Liao, X.},
  \bibinfo{author}{Dong, J.}, \bibinfo{year}{2027}.
\newblock \bibinfo{title}{Integrating response time and attention duration in
  {B}ayesian preference learning for multiple criteria decision aiding}.
\newblock \bibinfo{journal}{European Journal of Operational Research}
  \bibinfo{volume}{337}, \bibinfo{pages}{3616--3637}.
\newblock \DOIprefix\doi{10.1016/j.ejor.2026.10.012}.
\bibitem[{Kadzi{\'n}ski et~al.(2012a)Kadzi{\'n}ski, Greco and
  S{\l}owi{\'n}ski}]{kadzinski2012extreme}
\bibinfo{author}{Kadzi{\'n}ski, M.}, \bibinfo{author}{Greco, S.},
  \bibinfo{author}{S{\l}owi{\'n}ski, R.}, \bibinfo{year}{2012}a.
\newblock \bibinfo{title}{Extreme ranking analysis in robust ordinal
  regression}.
\newblock \bibinfo{journal}{Omega} \bibinfo{volume}{40},
  \bibinfo{pages}{488--501}.
\newblock \DOIprefix\doi{10.1016/j.omega.2011.09.003}.
\bibitem[{Kadzi{\'n}ski et~al.(2012b)Kadzi{\'n}ski, Greco and
  S{\l}owi{\'n}ski}]{kadzinski2012representative}
\bibinfo{author}{Kadzi{\'n}ski, M.}, \bibinfo{author}{Greco, S.},
  \bibinfo{author}{S{\l}owi{\'n}ski, R.}, \bibinfo{year}{2012}b.
\newblock \bibinfo{title}{Selection of a representative set of parameters for
  robust ordinal regression outranking methods}.
\newblock \bibinfo{journal}{Computers \& Operations Research}
  \bibinfo{volume}{39}, \bibinfo{pages}{2500--2519}.
\newblock \DOIprefix\doi{10.1016/j.cor.2011.12.023}.
\bibitem[{Kadzi{\'n}ski et~al.(2025)Kadzi{\'n}ski, W{\'o}jcik and
  Ghaderi}]{kadzinski2025sorting}
\bibinfo{author}{Kadzi{\'n}ski, M.}, \bibinfo{author}{W{\'o}jcik, M.},
  \bibinfo{author}{Ghaderi, M.}, \bibinfo{year}{2025}.
\newblock \bibinfo{title}{From investigation of expressiveness and robustness
  to a comprehensive value-based framework for multiple criteria sorting
  problems}.
\newblock \bibinfo{journal}{Omega} \bibinfo{volume}{131},
  \bibinfo{pages}{103203}.
\newblock \DOIprefix\doi{10.1016/j.omega.2024.103203}.
\bibitem[{Lee(2016)}]{lee2016strategy}
\bibinfo{author}{Lee, M.D.}, \bibinfo{year}{2016}.
\newblock \bibinfo{title}{{B}ayesian outcome-based strategy classification}.
\newblock \bibinfo{journal}{Behavior Research Methods} \bibinfo{volume}{48},
  \bibinfo{pages}{29--41}.
\newblock \DOIprefix\doi{10.3758/s13428-014-0557-9}.
\bibitem[{Leyva~L{\'o}pez et~al.(2022)Leyva~L{\'o}pez, Solares and
  Figueira}]{leyva2022electre3}
\bibinfo{author}{Leyva~L{\'o}pez, J.C.}, \bibinfo{author}{Solares, E.},
  \bibinfo{author}{Figueira, J.R.}, \bibinfo{year}{2022}.
\newblock \bibinfo{title}{An evolutionary approach for inferring the model
  parameters of the hierarchical {ELECTRE III} method}.
\newblock \bibinfo{journal}{Information Sciences} \bibinfo{volume}{607},
  \bibinfo{pages}{705--726}.
\newblock \DOIprefix\doi{10.1016/j.ins.2022.06.014}.
\bibitem[{Marichal and Roubens(2000)}]{marichal2000weights}
\bibinfo{author}{Marichal, J.L.}, \bibinfo{author}{Roubens, M.},
  \bibinfo{year}{2000}.
\newblock \bibinfo{title}{Determination of weights of interacting criteria from
  a reference set}.
\newblock \bibinfo{journal}{European Journal of Operational Research}
  \bibinfo{volume}{124}, \bibinfo{pages}{641--650}.
\newblock \DOIprefix\doi{10.1016/S0377-2217(99)00182-4}.
\bibitem[{Martyn and Kadzi{\'n}ski(2023)}]{martyn2023deep}
\bibinfo{author}{Martyn, K.}, \bibinfo{author}{Kadzi{\'n}ski, M.},
  \bibinfo{year}{2023}.
\newblock \bibinfo{title}{Deep preference learning for multiple criteria
  decision analysis}.
\newblock \bibinfo{journal}{European Journal of Operational Research}
  \bibinfo{volume}{305}, \bibinfo{pages}{781--805}.
\newblock \DOIprefix\doi{10.1016/j.ejor.2022.06.053}.
\bibitem[{Mousseau et~al.(2003)Mousseau, Figueira, Dias, Gomes~da Silva and
  Cl{\'\i}maco}]{mousseau2003inconsistencies}
\bibinfo{author}{Mousseau, V.}, \bibinfo{author}{Figueira, J.},
  \bibinfo{author}{Dias, L.}, \bibinfo{author}{Gomes~da Silva, C.},
  \bibinfo{author}{Cl{\'\i}maco, J.}, \bibinfo{year}{2003}.
\newblock \bibinfo{title}{Resolving inconsistencies among constraints on the
  parameters of an {MCDA} model}.
\newblock \bibinfo{journal}{European Journal of Operational Research}
  \bibinfo{volume}{147}, \bibinfo{pages}{72--93}.
\newblock \DOIprefix\doi{10.1016/S0377-2217(02)00233-3}.
\bibitem[{M{\"u}ller et~al.(2022)M{\"u}ller, Hollmann, Pineda~Arango, Grabocka
  and Hutter}]{muller2022pfn}
\bibinfo{author}{M{\"u}ller, S.}, \bibinfo{author}{Hollmann, N.},
  \bibinfo{author}{Pineda~Arango, S.}, \bibinfo{author}{Grabocka, J.},
  \bibinfo{author}{Hutter, F.}, \bibinfo{year}{2022}.
\newblock \bibinfo{title}{Transformers can do {B}ayesian inference}, in:
  \bibinfo{booktitle}{International Conference on Learning Representations}.
\newblock \href{http://arxiv.org/abs/2112.10510}{{\tt arXiv:2112.10510}}.
\bibitem[{Opricovic and Tzeng(2004)}]{opricovic2004vikor}
\bibinfo{author}{Opricovic, S.}, \bibinfo{author}{Tzeng, G.H.},
  \bibinfo{year}{2004}.
\newblock \bibinfo{title}{Compromise solution by {MCDM} methods: A comparative
  analysis of {VIKOR} and {TOPSIS}}.
\newblock \bibinfo{journal}{European Journal of Operational Research}
  \bibinfo{volume}{156}, \bibinfo{pages}{445--455}.
\newblock \DOIprefix\doi{10.1016/S0377-2217(03)00020-1}.
\bibitem[{{\"O}zt{\"u}rk et~al.(2005){\"O}zt{\"u}rk, Tsouki{\`a}s and
  Vincke}]{ozturk2005preference}
\bibinfo{author}{{\"O}zt{\"u}rk, M.}, \bibinfo{author}{Tsouki{\`a}s, A.},
  \bibinfo{author}{Vincke, P.}, \bibinfo{year}{2005}.
\newblock \bibinfo{title}{Preference modelling}, in: \bibinfo{editor}{Figueira,
  J.}, \bibinfo{editor}{Greco, S.}, \bibinfo{editor}{Ehrgott, M.} (Eds.),
  \bibinfo{booktitle}{Multiple Criteria Decision Analysis: State of the Art
  Surveys}. \bibinfo{publisher}{Springer}, \bibinfo{address}{New York}, pp.
  \bibinfo{pages}{27--59}.
\newblock \DOIprefix\doi{10.1007/0-387-23081-5_2}.
\bibitem[{Radev et~al.(2023)Radev, D'Alessandro, Mertens, Voss, K{\"o}the and
  B{\"u}rkner}]{radev2021comparison}
\bibinfo{author}{Radev, S.T.}, \bibinfo{author}{D'Alessandro, M.},
  \bibinfo{author}{Mertens, U.K.}, \bibinfo{author}{Voss, A.},
  \bibinfo{author}{K{\"o}the, U.}, \bibinfo{author}{B{\"u}rkner, P.C.},
  \bibinfo{year}{2023}.
\newblock \bibinfo{title}{Amortized {B}ayesian model comparison with evidential
  deep learning}.
\newblock \bibinfo{journal}{IEEE Transactions on Neural Networks and Learning
  Systems} \bibinfo{volume}{34}, \bibinfo{pages}{4903--4917}.
\newblock \DOIprefix\doi{10.1109/TNNLS.2021.3124052}.
\bibitem[{Roy(1978)}]{roy1978electre3}
\bibinfo{author}{Roy, B.}, \bibinfo{year}{1978}.
\newblock \bibinfo{title}{{ELECTRE III}: un algorithme de classements fond{\'e}
  sur une repr{\'e}sentation floue des pr{\'e}f{\'e}rences en pr{\'e}sence de
  crit{\`e}res multiples}.
\newblock \bibinfo{journal}{Cahiers du CERO} \bibinfo{volume}{20},
  \bibinfo{pages}{3--24}.
\bibitem[{Roy(1985)}]{roy1985methodologie}
\bibinfo{author}{Roy, B.}, \bibinfo{year}{1985}.
\newblock \bibinfo{title}{M{\'e}thodologie multicrit{\`e}re d'aide {\`a} la
  d{\'e}cision}.
\newblock \bibinfo{publisher}{Economica}, \bibinfo{address}{Paris}.
\bibitem[{Roy(1993)}]{roy1993decision}
\bibinfo{author}{Roy, B.}, \bibinfo{year}{1993}.
\newblock \bibinfo{title}{Decision science or decision-aid science?}
\newblock \bibinfo{journal}{European Journal of Operational Research}
  \bibinfo{volume}{66}, \bibinfo{pages}{184--203}.
\newblock \DOIprefix\doi{10.1016/0377-2217(93)90312-B}.
\bibitem[{Roy and S{\l}owi{\'n}ski(1993)}]{roy1993distance}
\bibinfo{author}{Roy, B.}, \bibinfo{author}{S{\l}owi{\'n}ski, R.},
  \bibinfo{year}{1993}.
\newblock \bibinfo{title}{Criterion of distance between technical programming
  and socio-economic priority}.
\newblock \bibinfo{journal}{RAIRO -- Recherche Op{\'e}rationnelle}
  \bibinfo{volume}{27}, \bibinfo{pages}{45--60}.
\newblock \DOIprefix\doi{10.1051/ro/1993270100451}.
\bibitem[{Roy and S{\l}owi{\'n}ski(2013)}]{roy2013questions}
\bibinfo{author}{Roy, B.}, \bibinfo{author}{S{\l}owi{\'n}ski, R.},
  \bibinfo{year}{2013}.
\newblock \bibinfo{title}{Questions guiding the choice of a multicriteria
  decision aiding method}.
\newblock \bibinfo{journal}{EURO Journal on Decision Processes}
  \bibinfo{volume}{1}, \bibinfo{pages}{69--97}.
\newblock \DOIprefix\doi{10.1007/s40070-013-0004-7}.
\bibitem[{Ru et~al.(2022)Ru, Liu, Kadzi{\'n}ski and Liao}]{ru2022bayesian}
\bibinfo{author}{Ru, Z.}, \bibinfo{author}{Liu, J.},
  \bibinfo{author}{Kadzi{\'n}ski, M.}, \bibinfo{author}{Liao, X.},
  \bibinfo{year}{2022}.
\newblock \bibinfo{title}{Bayesian ordinal regression for multiple criteria
  choice and ranking}.
\newblock \bibinfo{journal}{European Journal of Operational Research}
  \bibinfo{volume}{299}, \bibinfo{pages}{600--620}.
\newblock \DOIprefix\doi{10.1016/j.ejor.2021.09.028}.
\bibitem[{Tsouki{\`a}s and Vincke(1997)}]{tsoukias1997extended}
\bibinfo{author}{Tsouki{\`a}s, A.}, \bibinfo{author}{Vincke, P.},
  \bibinfo{year}{1997}.
\newblock \bibinfo{title}{Extended preference structures in multicriteria
  decision aid}, in: \bibinfo{booktitle}{Multicriteria Analysis}.
  \bibinfo{publisher}{Springer}, pp. \bibinfo{pages}{37--50}.
\newblock \DOIprefix\doi{10.1007/978-3-642-60667-0_5}.
\bibitem[{Vaidya and Kumar(2006)}]{vaidya2006ahp}
\bibinfo{author}{Vaidya, O.S.}, \bibinfo{author}{Kumar, S.},
  \bibinfo{year}{2006}.
\newblock \bibinfo{title}{Analytic hierarchy process: An overview of
  applications}.
\newblock \bibinfo{journal}{European Journal of Operational Research}
  \bibinfo{volume}{169}, \bibinfo{pages}{1--29}.
\newblock \DOIprefix\doi{10.1016/j.ejor.2004.04.028}.
\bibitem[{van Valkenhoef and Tervonen(2016)}]{vanvalkenhoef2016entropy}
\bibinfo{author}{van Valkenhoef, G.}, \bibinfo{author}{Tervonen, T.},
  \bibinfo{year}{2016}.
\newblock \bibinfo{title}{Entropy-optimal weight constraint elicitation with
  additive multi-attribute utility models}.
\newblock \bibinfo{journal}{Omega} \bibinfo{volume}{64},
  \bibinfo{pages}{1--12}.
\newblock \DOIprefix\doi{10.1016/j.omega.2015.10.014}.
\bibitem[{Vaswani et~al.(2017)Vaswani, Shazeer, Parmar, Uszkoreit, Jones,
  Gomez, Kaiser and Polosukhin}]{vaswani2017attention}
\bibinfo{author}{Vaswani, A.}, \bibinfo{author}{Shazeer, N.},
  \bibinfo{author}{Parmar, N.}, \bibinfo{author}{Uszkoreit, J.},
  \bibinfo{author}{Jones, L.}, \bibinfo{author}{Gomez, A.N.},
  \bibinfo{author}{Kaiser, {\L}.}, \bibinfo{author}{Polosukhin, I.},
  \bibinfo{year}{2017}.
\newblock \bibinfo{title}{Attention is all you need}, in:
  \bibinfo{booktitle}{Advances in Neural Information Processing Systems},
  \bibinfo{publisher}{Curran Associates, Inc.}
\bibitem[{Vincke(1992)}]{vincke1992multicriteria}
\bibinfo{author}{Vincke, P.}, \bibinfo{year}{1992}.
\newblock \bibinfo{title}{Multicriteria Decision-Aid}.
\newblock \bibinfo{publisher}{John Wiley \& Sons}.
\bibitem[{Wang et~al.(2026)Wang, Mao, Kadzi{\'n}ski, Liu and
  Liao}]{wang2025construction}
\bibinfo{author}{Wang, Y.}, \bibinfo{author}{Mao, X.},
  \bibinfo{author}{Kadzi{\'n}ski, M.}, \bibinfo{author}{Liu, J.},
  \bibinfo{author}{Liao, X.}, \bibinfo{year}{2026}.
\newblock \bibinfo{title}{A {B}ayesian interactive preference elicitation
  framework based on {M}onte {C}arlo tree search for multiple criteria decision
  aiding}.
\newblock \bibinfo{journal}{IISE Transactions}
  \DOIprefix\doi{10.1080/24725854.2026.2776221}. \bibinfo{note}{advance online
  publication}.
\bibitem[{W{\k{a}}tr{\'o}bski et~al.(2019)W{\k{a}}tr{\'o}bski, Jankowski,
  Ziemba, Karczmarczyk and Zio{\l}o}]{watrobski2019framework}
\bibinfo{author}{W{\k{a}}tr{\'o}bski, J.}, \bibinfo{author}{Jankowski, J.},
  \bibinfo{author}{Ziemba, P.}, \bibinfo{author}{Karczmarczyk, A.},
  \bibinfo{author}{Zio{\l}o, M.}, \bibinfo{year}{2019}.
\newblock \bibinfo{title}{Generalised framework for multi-criteria method
  selection}.
\newblock \bibinfo{journal}{Omega} \bibinfo{volume}{86},
  \bibinfo{pages}{107--124}.
\newblock \DOIprefix\doi{10.1016/j.omega.2018.07.004}.
\bibitem[{Zhang et~al.(2025)Zhang, Huang, Kaski and
  Martinelli}]{zhang2025pabbo}
\bibinfo{author}{Zhang, X.}, \bibinfo{author}{Huang, D.},
  \bibinfo{author}{Kaski, S.}, \bibinfo{author}{Martinelli, J.},
  \bibinfo{year}{2025}.
\newblock \bibinfo{title}{{PABBO}: Preferential amortized black-box
  optimization}, in: \bibinfo{booktitle}{International Conference on Learning
  Representations}.
\newblock \href{http://arxiv.org/abs/2503.00924}{{\tt arXiv:2503.00924}}.

\end{thebibliography}

\end{document}